\documentclass[10pt,twocolumn,letterpaper]{article}
\usepackage[T1]{fontenc}
\usepackage{cvpr}
\usepackage{microtype}
\usepackage{array}
\usepackage{multirow}
\usepackage{pgfplots}
\pgfplotsset{compat=1.18}

\usepackage{bm}
\newcommand{\bx}{\bm{x}}
\newcommand{\by}{\bm{y}}
\newcommand{\bz}{\bm{z}}
\newcommand{\bv}{\bm{v}}
\newcommand{\bc}{\bm{c}}
\newcommand{\beps}{\bm{\epsilon}}
\newcommand{\ILR}{\bm{I}_{\mathrm{LR}}}
\newcommand{\IHR}{\bm{I}_{\mathrm{HR}}}
\newcommand{\ISR}{\bm{I}_{\mathrm{SR}}}
\newcommand{\hx}{\hat{\bx}}
\newcommand{\hz}{\hat{\bz}}
\newcommand{\xreal}{\bx_{\mathrm{real}}}
\newcommand{\xfake}{\bx_{\mathrm{fake}}}
\newcommand{\Lalign}{\mathcal{L}_{\mathrm{align}}}

\definecolor{cvprblue}{rgb}{0.21,0.49,0.74}
\definecolor{xsrcoral}{RGB}{252,156,144}
\definecolor{timegray}{RGB}{196,200,202}
\usepackage[pagebackref,breaklinks,colorlinks,allcolors=cvprblue,bookmarksnumbered]{hyperref}

\def\confName{CVPR}
\def\confYear{2027}

\makeatletter
\renewcommand\paragraph{\@startsection{paragraph}{4}{\z@}%
  {1.4ex \@plus 0.4ex \@minus .2ex}%
  {-1em}%
  {\normalfont\normalsize\bfseries}}
\def\cvprsection{\@startsection {section}{1}{\z@}
   {-10pt plus -2pt minus -2pt}{7pt} {\large\bf\raggedright\hyphenpenalty\@M\linepenalty\@M}}
\def\cvprsubsection{\@startsection {subsection}{2}{\z@}
   {-8pt plus -2pt minus -2pt}{5pt} {\elvbf\raggedright\hyphenpenalty\@M\linepenalty\@M}}
\makeatother

\newcommand{\best}[1]{\textbf{#1}}
\newcommand{\allv}{all-$\bv$}

\title{Let Diffusion Turn to Fidelity: A One-Step x-Prediction Diffusion Model for Faithful Real-World Image Super-Resolution}

\author{
    Luyang Xiao$^{1}$ \quad
    Zijiu Yang$^{1}$ \quad
    Yong Liu$^{1,2,3}$ \quad
    Yanyin Guo$^{1}$ \quad
    Junwei Li$^{1}$\thanks{Corresponding author.}\\[5pt]
    {\small $^{1}$Zhejiang University \quad
    $^{2}$DAMO Academy, Alibaba Group \quad
    $^{3}$HuPan Laboratory}\\[4pt]
    {\ttfamily\small xiaoluyang@zju.edu.cn}
}

\hypersetup{
    pdfauthor={Luyang Xiao, Zijiu Yang, Yong Liu, Yanyin Guo, Junwei Li},
    pdftitle={Let Diffusion Turn to Fidelity: A One-Step x-Prediction Diffusion Model for Faithful Real-World Image Super-Resolution}
}
\AddToHook{cmd/@maketitle/after}{%
\begingroup
\centering
\includegraphics[width=\textwidth]{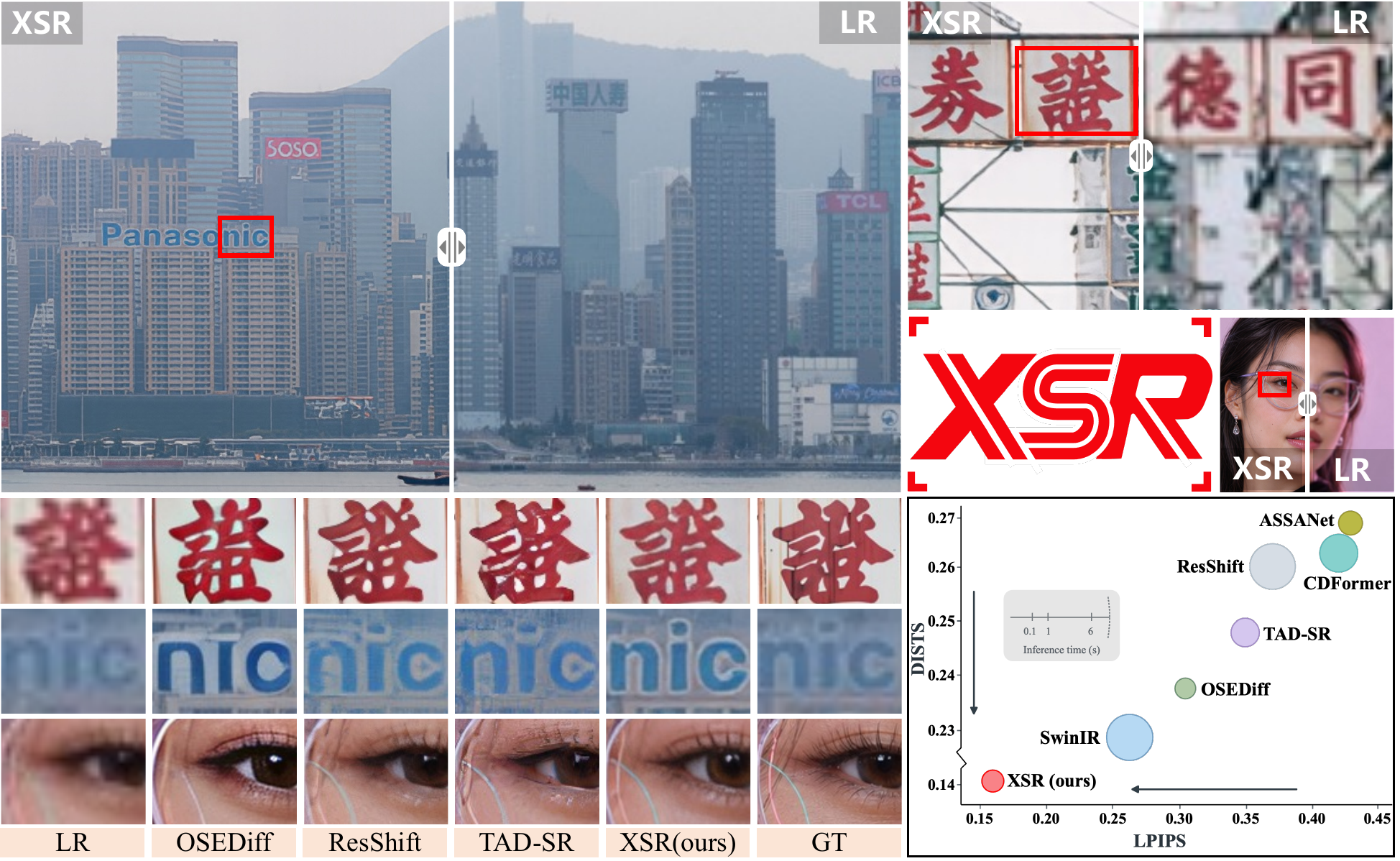}\par
\captionsetup{hypcap=false}
\captionof{figure}{\textbf{Performance comparison between our XSR and other state-of-the-art methods.} XSR recovers character strokes, sign lettering, and eye details that match the ground truth (GT) more closely than those of other methods. The quantitative comparison on the right shows better reference-based quality metrics for XSR than the other methods, alongside a short inference time.}
\label{fig:teaser}
\endgroup
\vspace{10pt}%
}

\newcommand{\suppltitlefigure}{%
  \begingroup\normalsize
  \includegraphics[width=\textwidth]{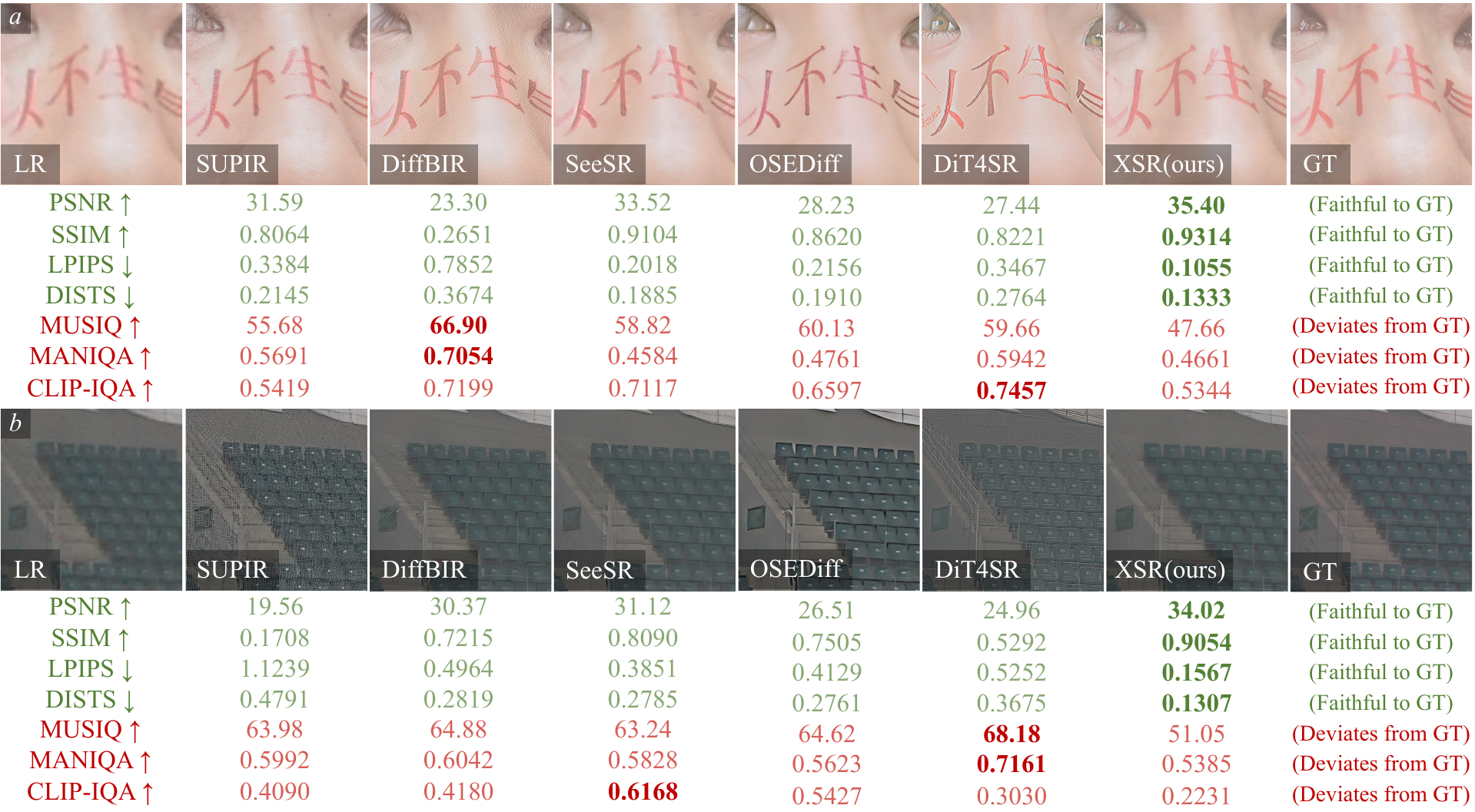}\par
  \captionsetup{hypcap=false}
  \captionof{figure}{\textbf{Qualitative and quantitative comparisons between different ISR methods using full-reference and no-reference metrics.} Green rows are full-reference metrics, which compare each output with the ground truth (GT); red rows are no-reference metrics, MUSIQ~\cite{ke2021musiq}, MANIQA~\cite{yang2022maniqa}, and CLIP-IQA~\cite{wang2023clipiqa}, which score each output on its own. The best value in each row is in bold. XSR leads all full-reference metrics on both images, whereas the no-reference metrics favor outputs with textures and structures that are absent from GT.}
  \label{fig:s-iqa}\par
  \endgroup
  \vspace{6pt}%
}
\patchcmd{\maketitlesupplementary}{\vspace{1.0em}}{\vspace{1.0em}\suppltitlefigure}{}%
  {\PackageError{supplementary}{Could not place the title figure}{}}

\begin{document}
\maketitle
\begin{abstract}
Diffusion models substantially improve perceptual quality in real-world image super-resolution through rich generative priors. However, existing methods still struggle to preserve fidelity to the low-resolution input, often leading to inconsistencies in reconstructed textures. Recently, JiT has demonstrated that x-prediction, which directly predicts clean features, enables more accurate denoising than velocity prediction, offering a new perspective for improving reconstruction fidelity. Motivated by this insight, we propose XSR, a one-step x-prediction diffusion model for faithful image super-resolution. Specifically, we introduce a training-friendly three-stage training pipeline: (i) training a multi-step super-resolution model by integrating low-resolution guidance into the attention mechanism of a pre-trained DiT-based diffusion model; (ii) developing an x-Predict transformation block alongside LoRA adapters in the model, enabling it to directly predict clean features from noisy ones; and (iii) distilling the multi-step super-resolution model into a one-step super-resolution model. As a result, XSR achieves state-of-the-art performance in both reconstruction fidelity and perceptual quality across multiple benchmark datasets while enabling efficient inference with only a single diffusion step.
\end{abstract}

\section{Introduction}
\label{sec:intro}

Real-world image super-resolution (Real-ISR) aims to recover a high-resolution (HR) image from a low-resolution (LR) input corrupted by complex, unknown degradations such as blur, noise, and compression.
As the lost details cannot be uniquely recovered, the problem is highly ill-posed.
Methods trained with pixel-wise losses favor fidelity but yield over-smoothed results, whereas GAN-based methods~\cite{liang2021swinir,zhang2021bsrgan,wang2021realesrgan} generate sharper details at the cost of unnatural artifacts, reflecting the perception--distortion trade-off~\cite{blau2018perception}.

Recently, pre-trained text-to-image diffusion models~\cite{esser2024sd3} have served as powerful generative priors for Real-ISR~\cite{wang2024stablesr,wu2024seesr,yu2024supir,duan2025dit4sr}, producing far more realistic details. However, the strong prior often overrides the weak evidence in the LR input, hallucinating content absent from the original scene. Unlike GAN artifacts, such errors look realistic yet change what the image depicts, \eg, character strokes or local geometry, as shown in \cref{fig:teaser}.

We argue that this problem stems in part from the prediction target: existing diffusion-based Real-ISR methods inherit noise or velocity prediction from their generative backbones. Both targets involve the sampled noise, which is unrelated to the scene, so the HR estimate is tied to the LR input only implicitly.
Although these targets are mathematically interconvertible with the clean data, JiT~\cite{li2026jit} shows that they differ in practice: clean data lie on a low-dimensional manifold whereas noised quantities do not, making direct prediction of the clean data ($\bx$-prediction) much easier for the network.
This formulation is naturally suited to Real-ISR, where the prediction target coincides with the quantity constrained by the LR input.

Motivated by this insight, we propose XSR, a one-step $\bx$-prediction diffusion model for faithful Real-ISR. Since strong pre-trained backbones such as SD3.5~\cite{esser2024sd3} are trained with velocity prediction, directly switching the prediction target would disrupt their generative priors. We therefore adopt a progressive three-stage training pipeline: we first inject LR guidance into the attention layers of the pre-trained DiT to obtain a multi-step SR model, then gradually convert it from velocity prediction to $\bx$-prediction, and finally distill it into a one-step model for efficient inference.

Our contributions are summarized as follows.
\begin{itemize}
  \item We observe that existing diffusion-based Real-ISR models can synthesize plausible details that compromise reconstruction fidelity, and relate this to their prediction target. Inspired by JiT, we propose XSR, which restores an image by directly predicting its clean latent.
  \item We develop a progressive pipeline that turns an SD3.5-based velocity predictor into a one-step $\bx$-prediction SR model. An x-Predict transformation block and X-LoRA adapters enable the conversion, and distribution matching distillation with paired reconstruction supervision yields the one-step model.
  \item Extensive experiments show that XSR achieves state-of-the-art reconstruction fidelity and perceptual quality on Real-ISR benchmarks in a single diffusion step.
\end{itemize}

\begin{figure*}[t]
\centering
\includegraphics[width=0.95\textwidth]{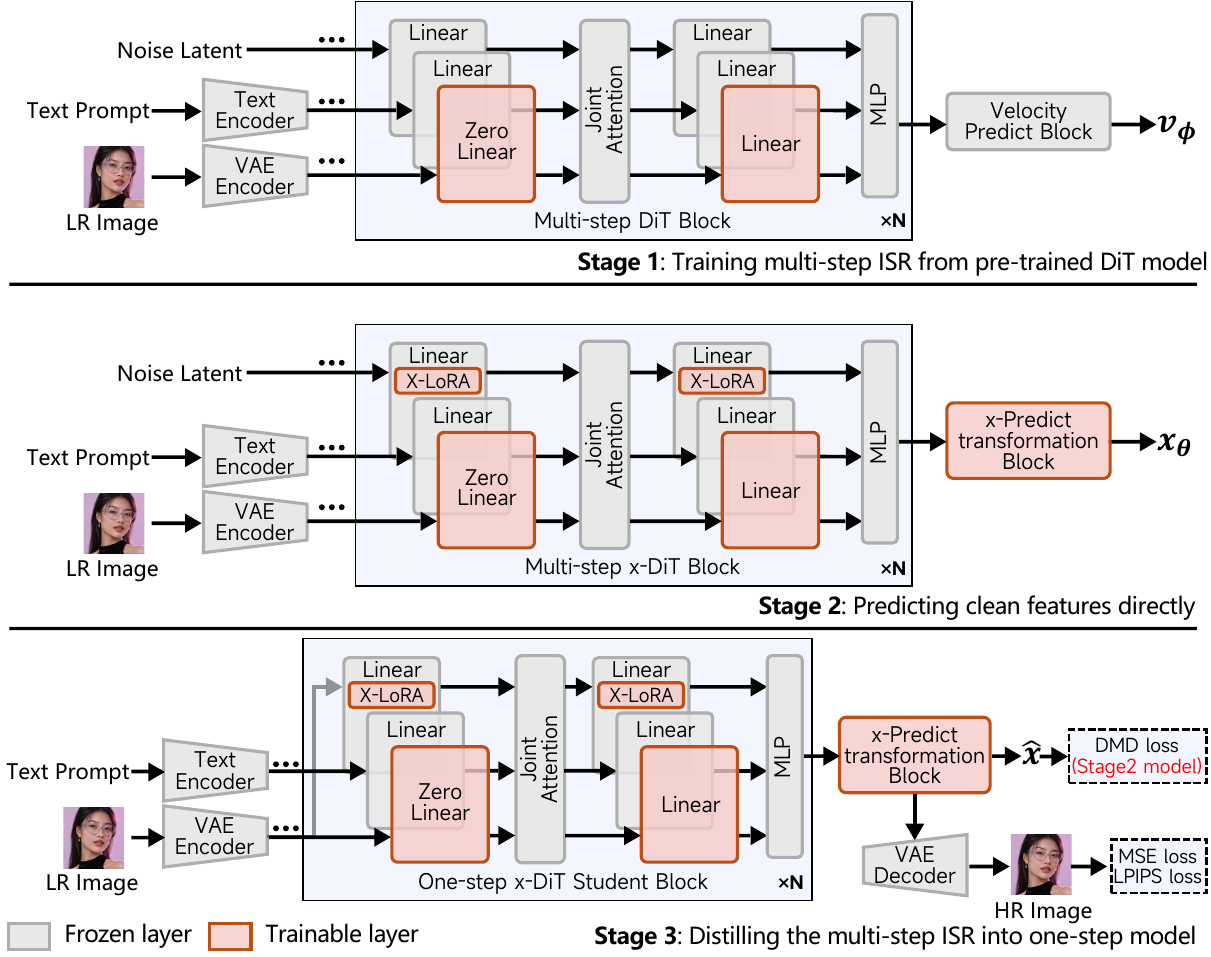}
\caption{\textbf{Architecture and training pipeline of XSR.} Stage~1 trains a multi-step super-resolution model on a pre-trained DiT-based diffusion model. Stage~2 introduces the x-Predict transformation block and X-LoRA to convert the ISR model to $\bx$-prediction. Stage~3 initializes a one-step student and two score models from the converted model, and trains the student with distribution matching and paired reconstruction.}
\label{fig:overview}
\end{figure*}

\section{Related Work}
\label{sec:related}

\paragraph{Diffusion-based Real-ISR.}
Early Real-ISR methods train GANs with practical degradation models~\cite{zhang2021bsrgan,wang2021realesrgan}. Recent works instead exploit the generative priors of pre-trained text-to-image diffusion models. StableSR~\cite{wang2024stablesr} modulates a frozen diffusion model with a time-aware encoder, DiffBIR~\cite{lin2024diffbir} decouples degradation removal from detail generation, SeeSR~\cite{wu2024seesr} introduces degradation-aware semantic prompts, and SUPIR~\cite{yu2024supir} scales up the prior with restoration-guided sampling. DreamClear~\cite{ai2024dreamclear} and DiT4SR~\cite{duan2025dit4sr} further move to diffusion transformers~\cite{peebles2023dit,esser2024sd3}. Despite their impressive perceptual quality, these methods retain the prediction target of the backbone, require tens of sampling steps, and may generate details that are inconsistent with the LR input.

\paragraph{Prediction targets of diffusion models.}
A denoising network may predict the noise~\cite{ho2020ddpm}, the velocity~\cite{salimans2022progressive,lipman2023flow,esser2024sd3}, or the clean data. JiT~\cite{li2026jit} disentangles the prediction space from the loss space and shows that $\bx$-prediction is markedly more tractable than predicting noised quantities, especially in high-dimensional pixel spaces, because clean data lie on a low-dimensional manifold. In SR, ResShift~\cite{yue2024resshift} also predicts the clean target, but it does not exploit a large-scale pre-trained generative prior, whereas methods built on pre-trained diffusion models still follow the noise or velocity prediction of their backbones. We bring $\bx$-prediction to such a pre-trained model in its latent space, converting an LR-guided velocity predictor with a dedicated head and low-rank adaptation~\cite{hu2022lora}. Unlike JiT, which trains $\bx$-prediction models from scratch in pixel space, this conversion aims to retain useful the generative prior of the pre-trained backbone.

\paragraph{One-step diffusion-based SR.}
To accelerate sampling, ResShift~\cite{yue2024resshift} shortens the diffusion chain by shifting the residual between LR and HR images, and SinSR~\cite{wang2024sinsr} distills it into a single step. OSEDiff~\cite{wu2024osediff} starts from the LR latent and regularizes a one-step generator with variational score distillation, while PiSA-SR~\cite{sun2025pisa} decouples pixel-level and semantic-level objectives with two LoRA modules. TSD-SR~\cite{dong2025tsdsr} and VOSR~\cite{wu2025screensr} adopt target score and consistency distillation, respectively, and FlashVSR~\cite{zhuang2026flashvsr} extends one-step distillation to streaming video SR. Distribution matching distillation (DMD)~\cite{yin2024dmd,yin2024dmd2} uses score differences to train a student at the distribution level. XSR combines DMD with paired reconstruction supervision to distill its $\bx$-prediction teacher.

\section{XSR: Let Diffusion Turn to Fidelity}
\label{sec:method}

\subsection{Overview}
\label{sec:method-overview}

We introduce two architectural components in a pre-trained DiT-based diffusion model as shown in \cref{fig:overview}: (i) an x-Predict transformation block that directly predicts clean HR latent features, and (ii) X-LoRA adapters in the attention projections of the noise stream that adapt the pre-trained velocity-prediction backbone to $\bx$-prediction.

\begin{figure}[t]
\centering
\includegraphics[width=\linewidth]{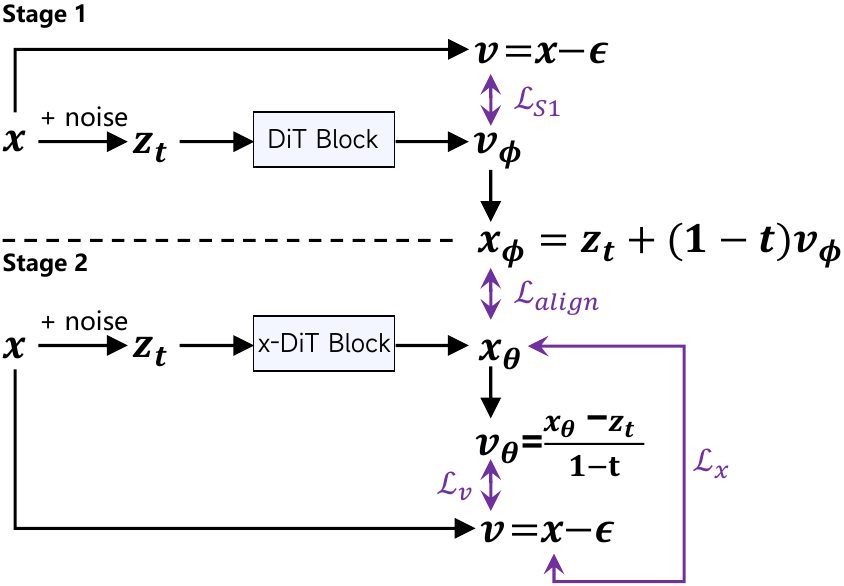}
\caption{\textbf{Trainable objectives of Stage~1 and Stage~2.} Stage~1 trains the LR stream. Stage~2 first trains only the x-Predict transformation block, then jointly trains x-Predict transformation block, X-LoRA, and the LR stream.}
\label{fig:process}
\end{figure}

To preserve the pre-trained generative prior during this adaptation, we develop a training-friendly, progressive three-stage pipeline (\cref{fig:overview,fig:process}): (i) adapting the pre-trained model into a multi-step SR model with LR guidance, (ii) progressively converting it from $\bv$-prediction to $\bx$-prediction, and (iii) distilling the multi-step model into a one-step SR model through distribution matching and paired reconstruction supervision.

Let $\ILR$ be an LR image, bicubically upsampled to the target size, and $\IHR$ its HR counterpart. A frozen VAE with encoder $\mathcal{E}$ and decoder $\mathcal{D}$ gives the LR latent $\by=\mathcal{E}(\ILR)$ and the clean HR latent $\bx=\mathcal{E}(\IHR)$. Both latents have 16 channels and the same spatial size. $\mathcal{D}$ inverts the latent normalization in $\mathcal{E}$, and $\bc$ denotes the text embedding.

We define the noisy latent $\bz_t$ and the flow velocity $\bv$ on the linear path~\cite{lipman2023flow}
\begin{equation}
 \bz_t = t\,\bx + (1-t)\,\beps,\qquad \bv=\bx-\beps,
 \label{eq:xsr-flow}
\end{equation}
where $\beps\sim\mathcal{N}(\bm{0},\mathbf{I})$ and the time $t\in[0,1]$ runs from noise to data, with $\operatorname{logit}(t)\sim\mathcal{N}(-0.8,0.8^2)$ in training. A subscript on $\bx$ or $\bv$ indicates the network that estimates it, and $\|\cdot\|^2$ is averaged over all elements.

\subsection{Stage 1: Training Multi-step ISR from Pre-trained DiT Model}
\label{sec:stage1}

\paragraph{LR guidance in joint attention.}
We build on the multi-modal diffusion transformer (MM-DiT) of SD3.5~\cite{esser2024sd3} and integrate LR guidance into its attention mechanism. Besides the text stream and the noise stream that carries the tokens of $\bz_t$, each DiT block is extended with an LR stream, whose tokens are obtained by patchifying $\by$ with the shared patch embedding. The LR tokens take part in joint attention through additional projections with zero-initialized injection layers, so that the noise tokens can retrieve spatial evidence from all LR positions together with semantic context from the text tokens. The LR stream also has its own output projection and residual connection, and a depth-wise convolution in the feed-forward path passes local LR details to the noise stream. Only these LR-related modules are trained, while the pre-trained transformer weights and the Velocity-Field Predict block remain frozen. The resulting network thus learns to exploit the LR input under the original $\bv$-prediction of the backbone.

\paragraph{Training objective.}
Let $\bv_\phi(\bz_t,t,\by,\bc)$ denote the velocity predicted by the Stage-1 model with trainable parameters $\phi$. Since SD3.5 is pre-trained with the reversed time direction, we feed it $1-t$ and negate its output to comply with \cref{eq:xsr-flow}. The model is trained with the $\bv$-loss
\begin{equation}
 \mathcal{L}_{\mathrm{S1}}=\mathbb{E}_{t,\bx,\beps}\,\big\|\bv_\phi(\bz_t,t,\by,\bc)-\bv\big\|^2 .
 \label{eq:xsr-stage1}
\end{equation}
Once trained, this multi-step SR model is frozen and serves as the teacher of Stage~2. By \cref{eq:xsr-flow}, its velocity implies the clean-latent estimate:
\begin{equation}
 \bx_\phi=\bz_t+(1-t)\,\bv_\phi(\bz_t,t,\by,\bc).
 \label{eq:xsr-teacher}
\end{equation}

\subsection{Stage 2: Predicting Clean Features Directly}
\label{sec:stage2}

The estimate in \cref{eq:xsr-teacher} is only derived from a predicted velocity; the Stage-1 network itself still regresses a noised quantity. Stage~2 lets the network predict the clean latent directly. It adds two components, the x-Predict transformation block and X-LoRA (\cref{fig:overview}), and trains them under supervision that is progressively handed over from the velocity teacher to the ground truth (\cref{fig:process}).

\paragraph{x-Predict transformation block.}
The Velocity-Field Predict block of the backbone maps the noise-stream tokens $\bm{h}$ of the last block to a velocity. Instead of replacing or fine-tuning this head, we keep it frozen and attach the x-Predict transformation block in parallel with it. The block reads the same tokens and outputs the clean latent,
\begin{equation}
 \begin{aligned}
 \bx_\theta(\bz_t,t,\by,\bc)&=\mathcal{H}_{\bx}(\bm{h},\bm{e}),\\
 \mathcal{H}_{\bx}&=\operatorname{Unpatchify}\circ\operatorname{Linear}\circ\operatorname{AdaLN},
 \end{aligned}
 \label{eq:xsr-xhead}
\end{equation}
where AdaLN is the adaptive layer normalization modulated by the timestep and pooled-text embedding $\bm{e}$, the linear layer projects each token to a latent patch, and unpatchifying restores the 16-channel latent. The block has the same structure as the Velocity-Field Predict block and is initialized from its weights, so the conversion starts from the output layer of the pre-trained model rather than from a random one. The parallel design has two benefits. First, the velocity prediction of the Stage-1 model remains available and directly provides the reference $\bx_\phi$ of \cref{eq:xsr-teacher} while the backbone is frozen. Second, the pre-trained output path is left intact, so the block only has to transform features that already encode the velocity into a clean-latent prediction.

\paragraph{X-LoRA.}
The x-Predict transformation block alone can only re-read features that were learned for velocity regression. To let the backbone itself form features suited to the new target while keeping its pre-trained weights, we attach rank-32 LoRA adapters~\cite{hu2022lora}, termed X-LoRA, to the frozen attention projections of the noise stream. For each such projection with weight $\bm{W}$, X-LoRA learns a low-rank residual $\bm{B}\bm{A}$ and leaves $\bm{W}$ untouched. The text stream and the remaining pre-trained weights stay frozen, and a DiT block whose noise-stream attention projections are equipped with X-LoRA is termed an x-DiT block. We denote all parameters trained in this stage by $\theta$, \ie, the x-Predict transformation block, X-LoRA, and, in the second phase described below, the LR stream.

\paragraph{Supervision in the \texorpdfstring{$\bx$}{x} and \texorpdfstring{$\bv$}{v} spaces.}
As in JiT~\cite{li2026jit}, the prediction space is decoupled from the loss space. By \cref{eq:xsr-flow}, the clean-latent prediction induces the velocity
\begin{equation}
 \bv_\theta=\frac{\bx_\theta-\bz_t}{\max(1-t,\,0.05)},
 \label{eq:xsr-induced-v}
\end{equation}
where the denominator is clipped for numerical stability near $t=1$. We supervise the model with three terms:
\begin{equation}
 \begin{aligned}
 \mathcal{L}_{\bv} &= \mathbb{E}_{t,\bx,\beps}\,\|\bv_\theta-\bv\|^{2},\\
 \mathcal{L}_{\bx} &= \mathbb{E}_{t,\bx,\beps}\,\|\bx_\theta-\bx\|^{2},\\
 \Lalign &=\mathbb{E}_{t,\bx,\beps}\,\|\bx_\theta-\bx_\phi\|^{2}.
 \end{aligned}
 \label{eq:xsr-stage2-terms}
\end{equation}
The first two terms supervise the model with the ground truth. Since $\bv_\theta-\bv=(\bx_\theta-\bx)/(1-t)$, the $\bv$-loss is an $\bx$-loss reweighted by $1/(1-t)^2$, which emphasizes low noise levels, whereas $\mathcal{L}_{\bx}$ introduces no additional time-dependent weight beyond the sampling distribution. The third term aligns the new prediction with the clean latent implied by the frozen Stage-1 teacher. Unlike the ground truth, this target is produced by the pre-trained model from the same input, so it tells the new head how to stay consistent with the generative prior and the LR guidance learned in Stage~1. The overall objective is:
\begin{equation}
 \mathcal{L}_{\mathrm{S2}}=\lambda_{\mathrm{align}}\Lalign
               +\lambda_{\bv}\mathcal{L}_{\bv}+0.05\,\mathcal{L}_{\bx},
 \label{eq:xsr-stage2}
\end{equation}
where $\lambda_{\mathrm{align}}$ and $\lambda_{\bv}$ change during training.

\paragraph{Progressive conversion.}
Abruptly switching the prediction target disrupts the pre-trained features (\cref{sec:ablation}), so we convert the model in two phases and move the supervision gradually from the teacher to the ground truth. \emph{Phase~a} trains only the x-Predict transformation block, with X-LoRA disabled and the LR stream frozen. Both heads thus read the same frozen features, and the block learns to transform them into clean latents under a dominant alignment term. \emph{Phase~b} jointly trains the x-Predict transformation block, the LR stream, and X-LoRA, so that the features themselves adapt to $\bx$-prediction. As the features now differ from those of Stage~1, $\bx_\phi$ comes from a separate frozen copy of the Stage-1 model. The loss weights follow
\begin{equation}
 \begin{aligned}
 \text{Phase a:}\;\; \lambda_{\mathrm{align}}&=1-0.3\,s, & \lambda_{\bv}&=0.1+0.2\,s,\\
 \text{Phase b:}\;\; \lambda_{\mathrm{align}}&=0.7\,(1-u), & \lambda_{\bv}&=0.3+0.7\,u,
 \end{aligned}
 \label{eq:xsr-schedule}
\end{equation}
where $s$ rises linearly from $0$ to $1$ over the last several iterations of Phase~a and $u$ rises linearly from $0$ to $1$ over the first several iterations of Phase~b. The weights thus start at $(1.0,0.1)$, reach $(0.7,0.3)$ when the backbone starts to adapt, and end at $(0,1)$, after which training continues with $\mathcal{L}_{\bv}$ and $\mathcal{L}_{\bx}$ only. In this way, the model never has to change its output space and its features at the same time, and the teacher is removed only after the new head has taken over. The resulting $\bx$-prediction model supports multi-step sampling with $\bv_\theta$ and initializes Stage~3.

\begin{table*}[t]
\centering
\caption{\textbf{Quantitative comparison on $\times4$ Real-ISR.} The best and second-best results are marked in \textbf{bold} and \underline{underlined}, respectively.}
\label{tab:quantitative}
\small
\renewcommand{\arraystretch}{.86}
\begin{tabular}{@{}llcccccc@{}}
\toprule
\textbf{Dataset} & \textbf{Method} & \textbf{PSNR} $\uparrow$ & \textbf{SSIM} $\uparrow$ &
\textbf{LPIPS} $\downarrow$ & \textbf{DISTS} $\downarrow$ & \textbf{MANIQA} $\uparrow$ & \textbf{FID} $\downarrow$ \\
\midrule
\multirow{14}{*}{\textbf{RealSet}} & BSRGAN~\cite{zhang2021bsrgan} & 25.290 & 0.6833 & 0.2573 & 0.1991 & 0.5225 & 126.44 \\
 & SwinIR~\cite{liang2021swinir} & 24.71 & 0.6831 & 0.2418 & 0.1911 & 0.5470 & 110.73 \\
 & ResShift~\cite{yue2024resshift} & 24.92 & 0.6839 & \underline{0.2348} & 0.1881 & 0.5487 & 104.66 \\
 & CDFormer~\cite{liu2024cdformer} & \underline{25.29} & 0.6841 & 0.5303 & 0.2979 & 0.3434 & 161.41 \\
 & DiffBIR~\cite{lin2024diffbir} & 23.40 & 0.5698 & 0.3134 & 0.2110 & \underline{0.6564} & 116.68 \\
 & DreamClear~\cite{ai2024dreamclear} & 24.86 & 0.6616 & 0.2509 & 0.1882 & 0.5429 & \textbf{92.08} \\
 & OSEDiff~\cite{wu2024osediff} & 23.92 & 0.6305 & 0.2525 & \underline{0.1794} & 0.6262 & 100.95 \\
 & SeeSR~\cite{wu2024seesr} & 24.27 & 0.6409 & 0.2692 & 0.1946 & 0.6416 & 109.16 \\
 & StableSR~\cite{wang2024stablesr} & 25.06 & \underline{0.6842} & 0.2408 & 0.1856 & 0.5771 & 102.97 \\
 & SUPIR~\cite{yu2024supir} & 21.54 & 0.4747 & 0.3939 & 0.2296 & \textbf{0.6777} & 136.32 \\
 & DiT4SR~\cite{duan2025dit4sr} & 22.58 & 0.5998 & 0.2828 & 0.1982 & 0.6349 & 120.59 \\
 & ASSANet~\cite{pan2026assanet} & 25.29 & 0.6842 & 0.5409 & 0.3073 & 0.3424 & 162.96 \\
 & TAD-SR~\cite{he2026tadsr} & 24.43 & 0.6545 & 0.2494 & 0.1794 & 0.5807 & 110.96 \\
 & \textbf{XSR (ours)} & \textbf{25.30} & \textbf{0.6843} & \textbf{0.2345} & \textbf{0.1793} & 0.5440 & \underline{95.12} \\
\midrule
\multirow{14}{*}{\textbf{RealSR}} & BSRGAN~\cite{zhang2021bsrgan} & 24.752 & 0.7401 & 0.2656 & 0.2124 & 0.5419 & 141.24 \\
 & SwinIR~\cite{liang2021swinir} & 24.72 & 0.7486 & \underline{0.2539} & \underline{0.1947} & 0.5235 & 129.43 \\
 & ResShift~\cite{yue2024resshift} & 23.96 & 0.7067 & 0.3279 & 0.2474 & 0.5108 & 128.07 \\
 & CDFormer~\cite{liu2024cdformer} & 25.87 & \underline{0.7497} & 0.3941 & 0.2421 & 0.3663 & 132.17 \\
 & DiffBIR~\cite{lin2024diffbir} & 23.32 & 0.6175 & 0.3656 & 0.2400 & \underline{0.6502} & 130.71 \\
 & DreamClear~\cite{ai2024dreamclear} & 23.46 & 0.6718 & 0.3269 & 0.2387 & 0.5341 & \underline{118.68} \\
 & OSEDiff~\cite{wu2024osediff} & 23.59 & 0.7074 & 0.2920 & 0.2127 & 0.6335 & 123.55 \\
 & SeeSR~\cite{wu2024seesr} & 23.60 & 0.6947 & 0.3008 & 0.2224 & 0.6452 & 125.49 \\
 & StableSR~\cite{wang2024stablesr} & 23.95 & 0.7240 & 0.2604 & 0.1990 & 0.5950 & 132.06 \\
 & SUPIR~\cite{yu2024supir} & 21.34 & 0.5093 & 0.4745 & 0.2691 & 0.6411 & 138.11 \\
 & DiT4SR~\cite{duan2025dit4sr} & 21.94 & 0.6380 & 0.3176 & 0.2227 & \textbf{0.6621} & 120.65 \\
 & ASSANet~\cite{pan2026assanet} & \underline{25.87} & 0.7496 & 0.3962 & 0.2429 & 0.3701 & 132.15 \\
 & TAD-SR~\cite{he2026tadsr} & 23.80 & 0.6884 & 0.3119 & 0.2323 & 0.5744 & 138.93 \\
 & \textbf{XSR (ours)} & \textbf{26.19} & \textbf{0.7556} & \textbf{0.1788} & \textbf{0.1516} & 0.5885 & \textbf{83.78} \\
\midrule
\multirow{14}{*}{\textbf{DRealSR}} & BSRGAN~\cite{zhang2021bsrgan} & 26.395 & 0.7740 & 0.2858 & 0.2144 & 0.4844 & 155.61 \\
 & SwinIR~\cite{liang2021swinir} & 26.23 & 0.7755 & 0.2743 & \underline{0.2040} & 0.4746 & 148.25 \\
 & ResShift~\cite{yue2024resshift} & 24.85 & 0.7038 & 0.3870 & 0.2632 & 0.4665 & 160.25 \\
 & CDFormer~\cite{liu2024cdformer} & \underline{27.90} & \underline{0.8074} & 0.4308 & 0.2658 & 0.3192 & 155.88 \\
 & DiffBIR~\cite{lin2024diffbir} & 24.05 & 0.5825 & 0.4675 & 0.2883 & 0.6221 & 180.17 \\
 & DreamClear~\cite{ai2024dreamclear} & 26.36 & 0.7211 & 0.3615 & 0.2537 & 0.4388 & 139.94 \\
 & OSEDiff~\cite{wu2024osediff} & 24.14 & 0.7138 & 0.3176 & 0.2221 & 0.5879 & \underline{135.97} \\
 & SeeSR~\cite{wu2024seesr} & 25.81 & 0.7404 & 0.3175 & 0.2315 & 0.6053 & 147.40 \\
 & StableSR~\cite{wang2024stablesr} & 26.70 & 0.7775 & \underline{0.2698} & 0.2066 & 0.4965 & 151.18 \\
 & SUPIR~\cite{yu2024supir} & 21.77 & 0.4378 & 0.6046 & 0.3034 & \textbf{0.6334} & 173.78 \\
 & DiT4SR~\cite{duan2025dit4sr} & 23.86 & 0.6491 & 0.3662 & 0.2434 & \underline{0.6246} & 159.01 \\
 & ASSANet~\cite{pan2026assanet} & 27.84 & 0.8071 & 0.4406 & 0.2706 & 0.3242 & 157.75 \\
 & TAD-SR~\cite{he2026tadsr} & 25.03 & 0.6910 & 0.3671 & 0.2477 & 0.5270 & 179.12 \\
 & \textbf{XSR (ours)} & \textbf{28.73} & \textbf{0.8081} & \textbf{0.1746} & \textbf{0.1464} & 0.5355 & \textbf{86.56} \\
\bottomrule
\end{tabular}
\end{table*}

\subsection{Stage 3: Distilling the Multi-step ISR into One-step Model}
\label{sec:stage3}

\paragraph{One-step student.}
The Stage-2 model still relies on iterative sampling. Because it predicts the clean latent directly, a single network evaluation already yields a restoration result, which makes it a natural initialization for a one-step student. The student starts from the LR latent $\by$ instead of Gaussian noise, which removes the uncertainty of noise sampling, while $\by$ still serves as the LR guidance:
\begin{equation}
 \hx=\bx_\theta(\by,\tau,\by,\bc),\qquad
 \ISR=\mathcal{D}(\hx),
 \label{eq:xsr-student}
\end{equation}
where $\tau\in[0,1]$ is a time label fed to the network in place of $t$. Since the input is the LR latent for every label, $\tau$ only selects the time embedding; it is sampled uniformly from $\{0,0.1,\ldots,1\}$ in training and fixed at inference. We keep updating the x-Predict transformation block, the LR stream, and X-LoRA, while the pre-trained backbone, the VAE, and the text encoders remain frozen.

\paragraph{Training objectives.}
To transfer the prior of the multi-step SR model to the student, we adopt distribution matching distillation (DMD)~\cite{yin2024dmd,yin2024dmd2}. Two score models are initialized from the Stage-2 model: the real score model is frozen, whereas the fake score model tracks the student outputs by training its own rank-32 LoRA with the denoising loss. Both are evaluated on a re-noised student output $\hz_t=t\,\hx+(1-t)\,\beps$ with $t\sim\mathcal{U}(0.1,0.9)$, and the difference between their clean-latent predictions gives the gradient of the DMD loss $\mathcal{L}_{\mathrm{DMD}}$ for the student. Classifier-free guidance~\cite{ho2022cfg} with a scale of $7$ is applied to the real score model only. Distribution matching alone does not tie an output to its own ground truth. To preserve fidelity to the observed scene, we further supervise the decoded image against $\IHR$ in pixel space:
\begin{equation}
 \mathcal{L}_{\mathrm{rec}}=\mathbb{E}\big[\|\ISR-\IHR\|^2
                  +0.5\,\mathrm{LPIPS}(\ISR,\IHR)\big],
 \label{eq:xsr-rec}
\end{equation}
where LPIPS is the perceptual distance of~\cite{zhang2018lpips}. The student minimizes $\mathcal{L}_{\mathrm{S3}}=\mathcal{L}_{\mathrm{rec}}+\lambda_{\mathrm{DMD}}\,\mathcal{L}_{\mathrm{DMD}}$ with $\lambda_{\mathrm{DMD}}=\lambda_0\min(1,k/1000)\,(1-0.8\,\tau)$, where $k$ is the iteration index and $\lambda_0$ balances the gradient norms of the two terms. At inference, XSR evaluates \cref{eq:xsr-student} once, so each image (or tile) requires a single forward pass of the transformer followed by VAE decoding. The two score models are used only during training.

\begin{figure*}[t]
\centering
\includegraphics[width=0.95\textwidth]{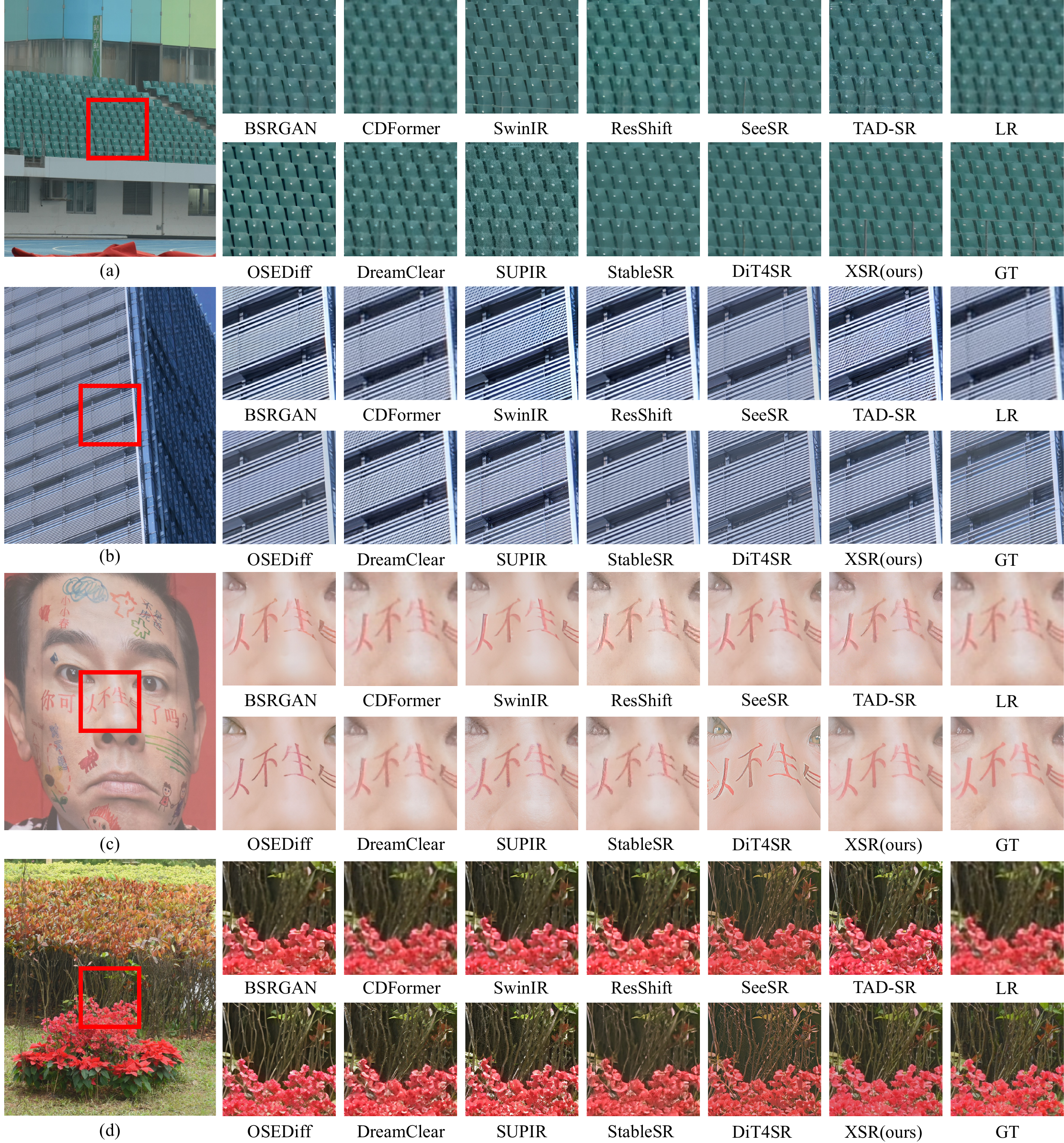}
\caption{\textbf{Qualitative comparison on four real-world images.} The red boxes indicate the enlarged regions. XSR preserves the geometry of the stadium seats in (a), the repeated facade structure in (b), the shapes and positions of the handwritten characters in (c), and the foliage and flowers in (d). GT denotes the paired high-resolution reference.}
\label{fig:qualitative}
\end{figure*}

\section{Experiments}
\label{sec:experiments}

\subsection{Experimental Setup}
\label{sec:setup}
\paragraph{Training data.}
Stage~1 is trained on DIV2K~\cite{agustsson2017div2k}, DIV8K~\cite{gu2019div8k}, Flickr2K~\cite{timofte2017ntire}, and
the first 10K face images from FFHQ~\cite{karras2019style} training sets. Stage~2 is trained on the real-captured LR--HR pairs of the DRealSR~\cite{wei2020drealsr} and RealSR~\cite{cai2019realsr} training sets. In Stage~3, 80\% of the training samples are drawn from the DRealSR~\cite{wei2020drealsr} and RealSR~\cite{cai2019realsr} datasets, and the remaining 20\% are drawn from LSDIR~\cite{li2023lsdir}, whose LR counterparts are synthesized online with the Real-ESRGAN degradation pipeline~\cite{wang2021realesrgan}.

\paragraph{Test data.}
We evaluate XSR on the DRealSR and RealSR test sets and on RealSet, a synthetic set of 100 pairs whose HR images, randomly selected from the DIV2K validation set~\cite{agustsson2017div2k} and ScreenSR~\cite{wu2025screensr}, are degraded by the Real-ESRGAN pipeline with random settings.

\paragraph{Implementation details.}
XSR uses the 16-channel VAE of SD3.5 Medium and LLaVA-v1.5-13B~\cite{liu2024llava15} prompts for real-captured training pairs and test LR inputs, while LSDIR uses a fixed prompt. We train with AdamW in bfloat16 precision on four NVIDIA A100 (80\,GB) GPUs and test on one. Stage~3 uses $512\times512$ HR crops and AlexNet-based LPIPS, and updates the student and the fake score model once per iteration with learning rates of $10^{-5}$ and $10^{-4}$, respectively.

\paragraph{Evaluation metrics.}
PSNR and SSIM~\cite{wang2004ssim} measure fidelity, LPIPS~\cite{zhang2018lpips} and DISTS~\cite{ding2020dists} measure reference-based perceptual quality, FID~\cite{heusel2017fid} compares image distributions, and MANIQA~\cite{yang2022maniqa} assesses no-reference quality using the model trained on PIPAL.

\subsection{Comparison with Existing Methods}
\label{sec:comparison}
\paragraph{Quantitative results.}
XSR achieves the best PSNR, SSIM, LPIPS, and DISTS on all three benchmarks (\cref{tab:quantitative}). On DRealSR and RealSR, it leads the runner-up by $0.8$/$0.3$~dB in PSNR and $0.0952$/$0.0751$ in LPIPS. XSR ranks first in FID on both real-captured sets and second on RealSet. MANIQA favors some baselines but can reward unfaithful textures~\cite{su2026rqi,zhang2025augmenting}.

\paragraph{Qualitative results.}
\Cref{fig:qualitative} shows four real-world examples. In (a) and (b), XSR restores the regular layout of the stadium seats and the repeated facade structure, whereas several methods blur them or introduce spurious patterns.
In (c), the handwritten characters restored by XSR follow the reference in both stroke shape and position. In (d), XSR preserves the thin stems and the layout of the flowers with fewer spurious edges.

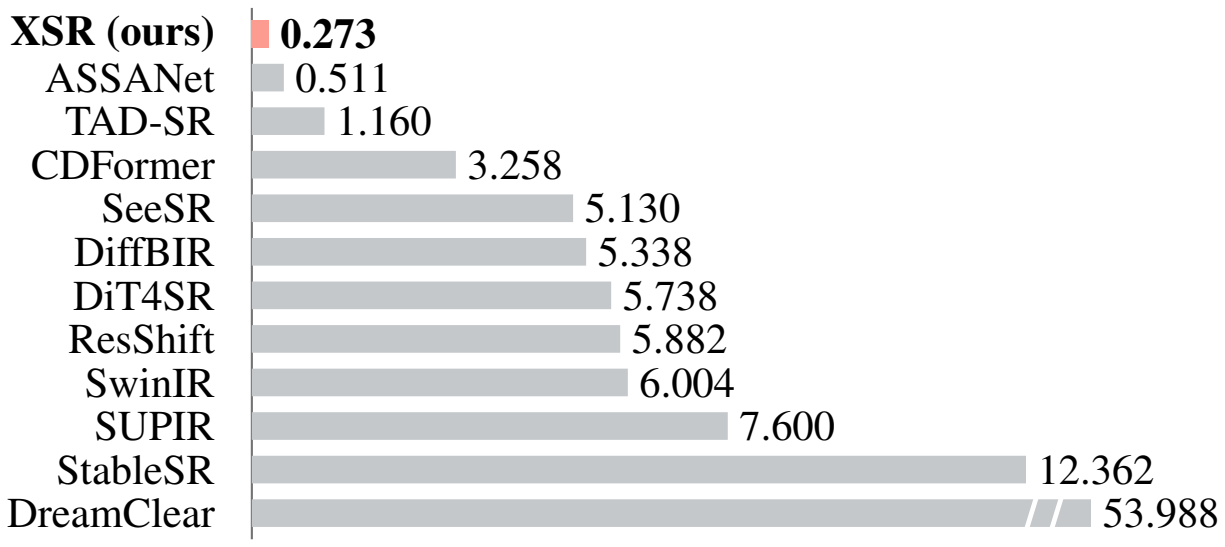
\begin{figure}[t]
\centering
\begin{tikzpicture}
\begin{axis}[
    xbar, bar width=5.2pt, bar shift=0pt,
    scale only axis, width=165pt, height=100pt,
    xmin=0, xmax=14, ymin=0.4, ymax=12.6, y dir=reverse,
    hide x axis,
    axis y line*=left, y axis line style={draw=black!55, line width=0.4pt},
    ytick={1,...,12}, ytick style={draw=none},
    yticklabels={\textbf{XSR (ours)}, ASSANet, TAD-SR, CDFormer, SeeSR, DiffBIR, DiT4SR, ResShift, SwinIR, SUPIR, StableSR, DreamClear},
    yticklabel style={font=\footnotesize, inner xsep=2.5pt},
    point meta=explicit symbolic,
    nodes near coords,
    every node near coord/.style={font=\footnotesize, anchor=west, inner xsep=2pt},
    clip=false,
]
\addplot[fill=timegray, draw=none] coordinates {
    (0.511,2) [0.511] (1.160,3) [1.160] (3.258,4) [3.258] (5.130,5) [5.130]
    (5.338,6) [5.338] (5.738,7) [5.738] (5.882,8) [5.882] (6.004,9) [6.004]
    (7.600,10) [7.600] (12.362,11) [12.362] (13.4,12) [53.988]};
\addplot[fill=xsrcoral, draw=none,
    every node near coord/.append style={font=\footnotesize\bfseries}]
    coordinates {(0.273,1) [0.273]};
\draw[white, line width=0.9pt] (axis cs:12.45,12) ++(-1.2pt,-3.9pt) -- ++(2.4pt,7.8pt);
\draw[white, line width=0.9pt] (axis cs:12.85,12) ++(-1.2pt,-3.9pt) -- ++(2.4pt,7.8pt);
\end{axis}
\end{tikzpicture}
\caption{\textbf{Inference time.} Mean seconds per image on one NVIDIA A100 (80\,GB) GPU.}
\label{fig:timing}
\end{figure}

\paragraph{Inference efficiency.}
We time each method on ten $128\times128$ inputs ($512\times512$ outputs) after a full warm-up run. The reported mean wall-clock time covers the SR process itself, including prompt encoding, latent encoding and decoding, and diffusion sampling, and excludes model initialization, image loading, external captioning, and post-processing. With a single diffusion step, XSR takes $0.273$~s per image (\cref{fig:timing}), which is $21.0\times$ and $18.8\times$ faster than the multi-step DiT4SR and SeeSR, respectively.

\subsection{User Study}
\label{sec:user-study}
\begin{figure}[t]
    \centering
    \includegraphics[width=\linewidth]{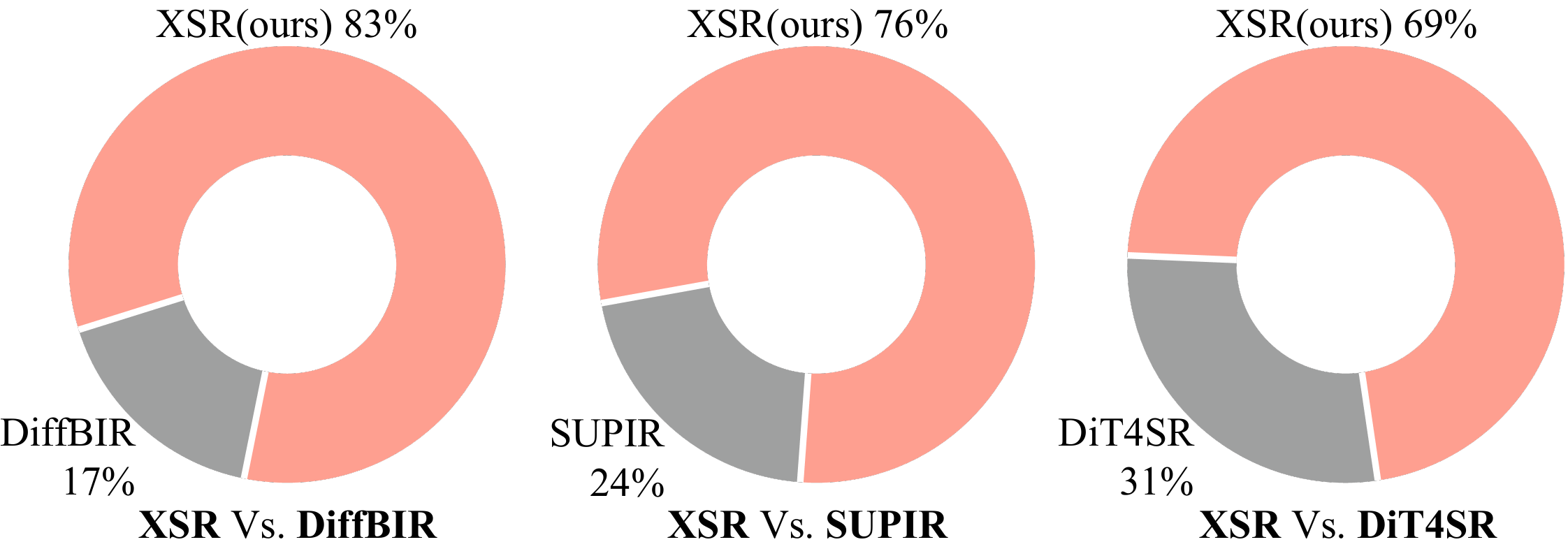}
    \caption{\textbf{User study results.} XSR is consistently preferred by human evaluators over the other methods.}
    \label{fig:userstudy}
\end{figure}

To evaluate fidelity as perceived by humans, we recruited 20 participants to compare XSR with three multi-step diffusion methods with strong generative priors: DiffBIR~\cite{lin2024diffbir}, SUPIR~\cite{yu2024supir}, and DiT4SR~\cite{duan2025dit4sr}. For each baseline, every participant judged five restoration pairs on images randomly sampled from DRealSR and RealSR and chose, in each pair, the output closer to the ground-truth HR image. The study thus rewards faithful reconstruction rather than visual appeal alone. As shown in \cref{fig:userstudy}, XSR received 83, 76, and 69 of the 100 votes against DiffBIR, SUPIR, and DiT4SR, respectively, \ie, 228 of all 300 votes (76\%). The preference remains clear even against DiT4SR, which, like XSR, builds on a pre-trained diffusion transformer. These results agree with the reference-based metrics in \cref{tab:quantitative}, indicating that the details restored by XSR are perceived as closer to the original scene.

\begin{table}[t]
    \centering
    \caption{\textbf{Ablation studies on DRealSR.} Higher PSNR and lower LPIPS and DISTS are better; the best result in each block is in bold. The conversion rows give the number of Stage-2 iterations, and the step count is the number of sampling steps.}
    \label{tab:ablation}
    \setlength{\tabcolsep}{9pt}
    \small
    \begin{tabular}{@{}lrrr@{}}
        \toprule
        Variant & PSNR $\uparrow$ & LPIPS $\downarrow$ & DISTS $\downarrow$ \\
        \midrule
        \multicolumn{4}{@{}l}{\emph{$\bv$-to-$\bx$ conversion}} \\
        Abrupt, 55k      & 26.66 & 0.2776 & 0.2201 \\
        Abrupt, 60k      & 26.50 & 0.2673 & 0.2166 \\
        Progressive, 55k & \textbf{27.00} & \textbf{0.2129} & \textbf{0.1579}\\
        \midrule
        \multicolumn{4}{@{}l}{\emph{One-step restoration}} \\
        Stage 2, 50 steps & 27.63 & 0.2047 & 0.1558 \\
        Stage 2, 1 step   & 25.37 & 0.3051 & 0.2185 \\
        Stage 3, 1 step   & \textbf{28.73} & \textbf{0.1746} & \textbf{0.1464}  \\
        \bottomrule
    \end{tabular}
\end{table}

\subsection{Ablation Study}
\label{sec:ablation}
All variants are evaluated on the same DRealSR testset with identical PSNR, LPIPS, and DISTS implementations (\cref{tab:ablation}).

\paragraph{Progressive $\bv$-to-$\bx$ conversion.}
We compare the progressive schedule (15k head-only iterations followed by 40k joint ones) with an abrupt variant that trains all modules jointly from the same Stage-1 model. With the same 55k budget, progressive conversion clearly lowers LPIPS and DISTS, and the gain persists when the abrupt variant is trained for 5k more iterations: LPIPS remains lower by $0.0544$ on DRealSR.

\paragraph{From multiple steps to one.}
Running the Stage-2 model in a single step severely degrades all metrics: compared with 50 steps, PSNR drops by $2.26$~dB and LPIPS rises by about $0.10$ on DRealSR. After 10k Stage-3 iterations, the one-step student instead surpasses the 50-step Stage-2 model in PSNR, with LPIPS and DISTS reduced. This gain reflects Stage~3 as a whole, including its LR-latent input and losses.

\section{Conclusion}
\label{sec:conclusion}
We have presented XSR, a one-step $\bx$-prediction diffusion model for faithful Real-ISR. Starting from a pre-trained DiT, we first incorporate LR guidance, then progressively transition the resulting multi-step SR model from velocity prediction to $\bx$-prediction, and finally distill it into a one-step model under the joint supervision of distribution matching and paired reconstruction. With a single diffusion step, XSR achieves the best full-reference fidelity and perceptual similarity scores among all compared methods on three Real-ISR benchmarks.

\clearpage
{\small
\pdfbookmark[1]{References}{references}
\bibliographystyle{ieeenat_fullname}
\bibliography{main}
}

\clearpage
\raggedbottom
\brokenpenalty=10000
\displaywidowpenalty=10000
\setlength{\tabcolsep}{5pt}
\renewcommand{\arraystretch}{1.10}
\setcounter{section}{0}
\setcounter{figure}{0}
\setcounter{table}{0}
\setcounter{equation}{0}
\renewcommand{\thesection}{\Alph{section}}
\renewcommand{\thefigure}{S\arabic{figure}}
\renewcommand{\thetable}{S\arabic{table}}
\renewcommand{\theequation}{S\arabic{equation}}
\renewcommand{\theHsection}{S\Alph{section}}
\renewcommand{\theHfigure}{S\arabic{figure}}
\renewcommand{\theHtable}{S\arabic{table}}
\renewcommand{\theHequation}{S\arabic{equation}}
\maketitlesupplementary
\pdfbookmark[0]{Supplementary Material}{supplementary}

\section{Overview}
\label{sec:overview}
\noindent This supplementary material complements the main paper with further analyses and visual results:
\begin{itemize}[nosep,leftmargin=*]
  \item \Cref{sec:s-iqa} explains why no-reference quality scores can disagree with reconstruction fidelity in Real-ISR.
  \item \Cref{sec:s-more} presents qualitative comparisons on more real-world images.
  \item \Cref{sec:s-xpred} analyzes the advantages of $\bx$-prediction over $\bv$-prediction.
  \item \Cref{sec:s-pix} compares XSR with other $\bx$-prediction SR schemes.
  \item \Cref{sec:s-stages,sec:s-conversion} analyze the three training stages and the $\bv$-to-$\bx$ progressive conversion in Stage~2.
  \item \Cref{sec:s-notation} collects the notation and short derivations of the equations in the main paper.
\end{itemize}
Figures, tables, and equations numbered with the prefix ``S'' belong to this supplementary material; all other numbers refer to the main paper.

\section{No-Reference Metrics Miss SR Fidelity}
\label{sec:s-iqa}

On the three benchmarks of \cref{tab:quantitative}, XSR achieves the best PSNR, SSIM, LPIPS, and DISTS, but several baselines, most notably SUPIR, DiffBIR, and DiT4SR, obtain higher MANIQA scores. This section examines the discrepancy on individual images and relates it to the user study of \cref{sec:user-study}.

\paragraph{Introduction of two kinds of quality metrics.}
Full-reference (FR) metrics, such as PSNR, SSIM~\cite{wang2004ssim}, LPIPS~\cite{zhang2018lpips}, and DISTS~\cite{ding2020dists}, compare a restored image with its ground truth (GT) and thus measure how faithfully the scene is recovered. No-reference (NR) metrics, such as MUSIQ~\cite{ke2021musiq}, MANIQA~\cite{yang2022maniqa}, and CLIP-IQA~\cite{wang2023clipiqa}, estimate perceived quality from the output alone. They tend to reward sharp edges, high contrast, and dense high-frequency texture. In real-world image super-resolution (Real-ISR), this is exactly the kind of detail that a strong generative prior adds when the LR evidence is weak, and an NR metric cannot tell whether such detail belongs to the scene. Invented textures, altered strokes, or extra structures can therefore raise NR scores while lowering FR scores, an instance of the perception--distortion trade-off~\cite{blau2018perception}. Recent studies likewise report that NR metrics can reward unfaithful textures in image super-resolution (ISR)~\cite{su2026rqi,zhang2025augmenting}.

\paragraph{Disagreement between visual fidelity and NR scores.}
\Cref{fig:s-iqa} shows two real-world images with all seven metrics. On both, XSR obtains the best FR scores but low NR scores compared with the other ISR outputs.

In the face with painted Chinese characters (\cref{fig:s-iqa}~(a)), DiffBIR receives the highest MUSIQ (66.90) and MANIQA (0.7054). It covers the skin with a dense woven texture and outlines the red strokes with dark, embossed edges, which also gives it the worst PSNR (23.30\,dB) and LPIPS (0.7852) in this example. DiT4SR leads CLIP-IQA (0.7457) after redrawing both eyes with bright, sharply outlined irises and adding a small cursive inscription near the lower-left stroke, none of which appear in GT. SUPIR darkens the stroke ends and scatters freckle-like dots over the skin. XSR keeps the soft paint edges, the even skin tone, and the shaded eye regions of GT, reaching 35.40\,dB PSNR, 0.9314 SSIM, and 0.1055 LPIPS, yet it has lower MUSIQ (47.66) and CLIP-IQA (0.5344) scores than these baselines.

In the stadium scene (\cref{fig:s-iqa}~(b)), DiT4SR receives the highest MUSIQ (68.18) and MANIQA (0.7161) while stamping a fake emblem on every seat back and drawing unfaithful railings and step edges along the aisle. SeeSR leads CLIP-IQA (0.6168) with bright patches on the seat backs, and SUPIR overlays a mesh-like pattern on the whole crop (19.56\,dB PSNR, 1.1239 LPIPS). XSR preserves the muted color of the seats, the thin rails in front of the lower rows, and the small labels on the seat backs. It obtains 34.02\,dB PSNR, 0.9054 SSIM, and 0.1567 LPIPS, but lower scores on all three NR metrics. In both examples, the outputs preferred by the NR metrics are sharper, and the additional sharpness comes from content that is not in the scene.

\paragraph{Agreement with human judgments.}
The user study of \cref{sec:user-study} asked 20 participants to choose the output closer to the GT image in each pair. Its three baselines, DiffBIR, SUPIR, and DiT4SR, are precisely the methods that hold every best and second-best MANIQA score in \cref{tab:quantitative}. Participants nevertheless chose XSR in 83, 76, and 69 out of the 100 comparisons against them (\cref{fig:userstudy}). Human observers asked to judge fidelity thus agree with the FR metrics, not with the NR ones. In conclusion, since Real-ISR aims to recover the captured scene rather than any plausible HR image, we regard FR metrics and human judgments of fidelity as the primary criteria, and NR metrics as a complementary measure of visual quality that does not account for fidelity.

\section{More Qualitative Comparisons}
\label{sec:s-more}

\begin{figure*}[t]
  \centering
  \includegraphics[width=\textwidth,keepaspectratio]{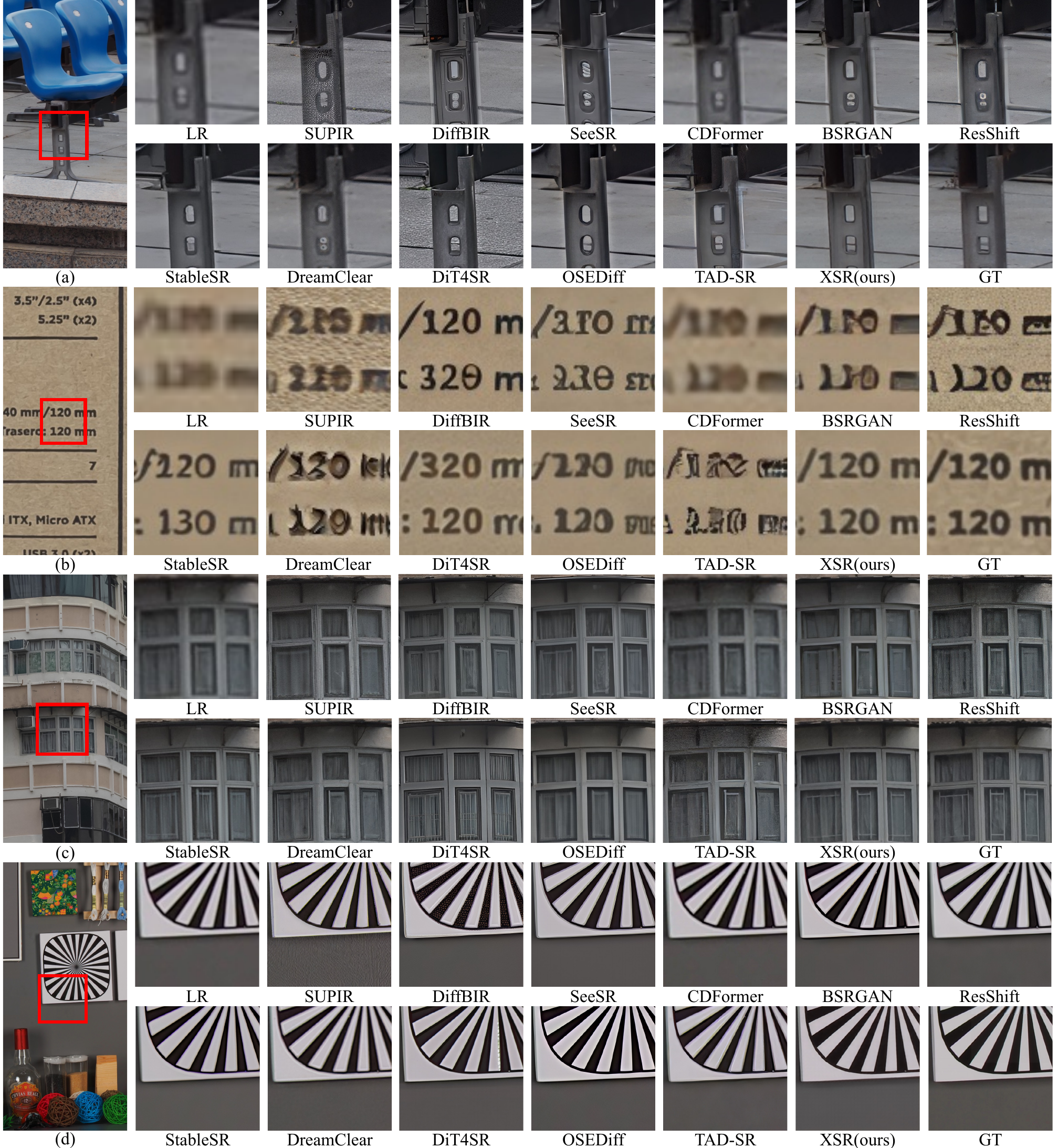}
  \caption{\textbf{Additional qualitative comparison on real-world images.} The red boxes in the left column mark the enlarged regions. XSR preserves the shapes of the two openings in the seat support (a), reads both printed numbers as 120 (b), restores the thin window frame (c), and keeps the clean boundaries between black and white sectors (d).}
  \label{fig:s-more}
\end{figure*}

\Cref{fig:s-more} extends \cref{fig:qualitative} with four further real-world images and 11 of the baselines in \cref{tab:quantitative}. Each crop contains a structure whose correct form is fixed by the scene, so that departures from GT are easy to identify.

As shown in \cref{fig:s-more}~(a), the post has two upright slots. XSR reproduces the shapes accurately. Other methods alter them: DiffBIR draws concentric outlines around both openings, SeeSR fills the upper slot with oblique stripes, BSRGAN, ResShift, and DreamClear turn the lower opening into a round eyelet, and SUPIR covers the post with a scale-like texture. As shown in \cref{fig:s-more}~(b), both lines read 120 in GT, and XSR recovers both numbers with the correct stroke widths. DiffBIR and DiT4SR each turn one of them into 320, StableSR and OSEDiff produce 130 and 220, respectively, and SeeSR misreads both, while SUPIR, BSRGAN, ResShift, and TAD-SR break the glyphs. Most of these errors are sharp but wrong digits rather than blur, which is the kind of hallucination that a fidelity-oriented model must avoid. As shown in \cref{fig:s-more}~(c), each lower casement contains thin vertical security bars. XSR restores the bars and keeps the mullions straight. DiT4SR draws bars in the upper panes as well and adds extra horizontal rails, SUPIR and OSEDiff omit the bars, and ResShift and TAD-SR add grain to the glass and to the wall above. As shown in \cref{fig:s-more}~(d), XSR keeps the black and white sectors flat, with straight boundaries and a plain wall below, as shown in GT. DiffBIR fills the black sectors with a dotted pattern, DiT4SR inserts a bright line into one black sector, SUPIR adds a streaked texture to the wall, and SeeSR, BSRGAN, ResShift, OSEDiff, and TAD-SR render the white sectors as raised bars with bright rims and dark outlines.

\section{\texorpdfstring{$\bx$}{x}-Prediction vs \texorpdfstring{$\bv$}{v}-Prediction}
\label{sec:s-xpred}

We first compare XSR with a velocity-prediction model trained on the same schedule (\cref{sec:s-fidelity-control}). We then use the analysis of JiT~\cite{li2026jit} to explain how the effective dimension of the prediction target could affect fidelity and test this explanation on the latent tokens that XSR predicts (\cref{sec:s-geometry-argument}).

\subsection{Quantitative Results}
\label{sec:s-fidelity-control}

\begin{table}[t]
  \centering
  \caption{\textbf{$\bx$-prediction versus velocity-prediction under the same training strategy.} Both models share Stage~1 and use identical data, iteration counts, and optimization settings in Stages~2 and~3. The all-$\bm{v}$ variant keeps the velocity head and omits the x-Predict transformation block and X-LoRA. Better results are in \best{bold}.}
  \label{tab:s-vpred}
  \setlength{\tabcolsep}{3.5pt}
  \begin{tabular}{@{}llcccc@{}}
    \toprule
    Dataset & Target & PSNR $\uparrow$ & SSIM $\uparrow$ & LPIPS $\downarrow$ & DISTS $\downarrow$\\
    \midrule
    \multirow[c]{2}{*}{DRealSR} & $\bv$ (\allv) & 28.65 & 0.8046 & 0.1768 & 0.1497\\
    & $\bx$ (XSR) & \best{28.73} & \best{0.8081} & \best{0.1746} & \best{0.1464}\\
    \midrule
    \multirow[c]{2}{*}{RealSR} & $\bv$ (\allv) & 26.11 & 0.7528 & 0.1792 & 0.1543\\
    & $\bx$ (XSR) & \best{26.19} & \best{0.7556} & \best{0.1788} & \best{0.1516}\\
    \bottomrule
  \end{tabular}
\end{table}

We train a variant, denoted all-$\bm{v}$, that never changes its prediction target. It shares Stage~1 with XSR, keeps the Velocity-Field Predict block as its output head, and removes the two components introduced for $\bm{x}$-prediction, the x-Predict transformation block and X-LoRA. Stages~2 and~3 use the same training data, iteration counts, and optimization settings as for XSR, with the network predicting velocity throughout. Wherever a clean-latent estimate is needed, it is computed from the predicted velocity using the linear relation in \cref{eq:xsr-teacher} of the main paper. The two models thus differ in the prediction target and in the modules that implement it. \Cref{tab:s-vpred} compares the final models. XSR achieves higher PSNR and SSIM and lower LPIPS and DISTS on both DRealSR and RealSR testsets. It therefore gives more faithful reconstructions under a matched training schedule.

\subsection{Theoretical Analysis}
\label{sec:s-geometry-argument}

JiT~\cite{li2026jit} argues that, under the manifold hypothesis, clean images concentrate near a low-dimensional manifold, while velocity also varies along directions introduced by the sampled noise. In their toy experiment, increasing the ambient dimension while keeping the data dimension and network width fixed made velocity prediction deteriorate, whereas direct clean-data prediction remained effective. Therefore, we aim to demonstrate that the conclusions of JiT~\cite{li2026jit} remain valid in our XSR through theoretical analysis and experimental verification.

For one XSR token, both targets have $D=64$ coordinates. On the flow path used in training, $\bm{v}=\bm{x}-\bm{\epsilon}$, where the clean HR latent $\bm{x}$ and the noise $\bm{\epsilon}\sim\mathcal{N}(\bm{0},I_D)$ are independent. Their population covariances therefore satisfy
\begin{equation}
  \Sigma_{\bm{v}}=\Sigma_{\bm{x}}+I_D
  \label{eq:s-geo-1}
\end{equation}
A principal direction with clean variance $\lambda_j$ therefore has velocity variance $\lambda_j+1$. Adding the same variance in every direction makes a nonuniform spectrum flatter after normalization. Even in a direction where clean HR tokens are nearly constant, the velocity target varies with each noise draw.

This matters for reconstruction because the velocity head must cancel that noise when recovering the HR latent. By \cref{eq:xsr-teacher} of the main paper, its clean estimate is
$\bx_\phi=\bz_t+(1-t)\,\bv_\phi(\bz_t,t,\by,\bc)$, with error
\begin{equation}
  \bx_\phi-\bm{x} =(1-t)(\bv_\phi-\bm{v})
  \label{eq:s-geo-2}
\end{equation}
For $t<1$, an error in a noise-dominated direction thus carries over to the clean estimate. A direct clean predictor can stay near the clean mean in that direction and incur little squared error there. For a model of finite capacity, this could favor faithful recovery by allowing it to focus on the directions in which HR content varies. The testable premise is that ground-truth HR tokens in latent space of XSR have a lower effective dimension than the corresponding velocity targets.

\paragraph{Empirical setup.}
To test this premise, we extract 12 non-overlapping $2\times2$ patches from the normalized SD3.5 latent of each of 1,200 randomly sampled DRealSR $\times4$ HR training images. This yields 14,400 clean tokens, each paired with an independent noise draw to form its velocity target. For each target $\bm{q}\in\{\bx,\bv,\beps\}$, we use the ordered eigenvalues $\lambda_1\ge\dots\ge\lambda_D$ of its sample covariance $\Sigma_{\bm{q}}$ to compute the cumulative explained variance~\cite{jolliffe2016principal} and participation ratio~\cite{litwinkumar2017optimal},
\begin{align}
  C_{\bm{q}}(k)
  &= \frac{\sum_{j=1}^{k}\lambda_j}{\sum_{j=1}^{D}\lambda_j},
  \label{eq:s-cev}\\
  \mathrm{PR}(\bm{q})
  &= \frac{\bigl(\sum_{j=1}^{D}\lambda_j\bigr)^2}
          {\sum_{j=1}^{D}\lambda_j^2}.
  \label{eq:s-pr}
\end{align}
We report $k_{95}=\min\{k\mid C_{\bm{q}}(k)\ge0.95\}$ and use TwoNN~\cite{facco2017twonn} on 6,000 random tokens for a relative comparison.

\begin{table}[t]
  \centering
  \caption{\textbf{Effective dimension of the three prediction targets} for $2\times2$ tokens of the SD3.5 VAE latent ($D=64$), the unit that XSR predicts. $k_{95}$ counts the components needed to retain $95\%$ of the variance. $\mathrm{PR}/D$ is the normalized participation ratio (\cref{eq:s-pr}). TwoNN gives a nonlinear dimension estimate and is used only to compare targets. Lower values indicate a more concentrated target, and the lowest value in each row is in \best{bold}.}
  \label{tab:s-geometry}
  \setlength{\tabcolsep}{5pt}
  \begin{tabular}{@{}lccc@{}}
    \toprule
    Measure & Clean latent $\bx$ & Velocity $\bv$ & Noise $\beps$\\
    \midrule
    $k_{95}$ & \best{36} & 60 & 61\\
    $\mathrm{PR}/D$ & \best{0.0578} & 0.3617 & 0.9954\\
    TwoNN & \best{20.55} & 37.47 & 39.17\\
    \bottomrule
  \end{tabular}
\end{table}

\begin{figure}[t]
  \centering
  \includegraphics[width=\linewidth]{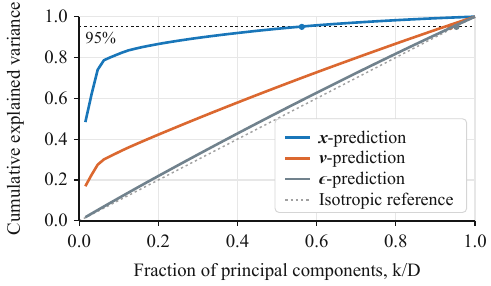}
  \caption{\textbf{Cumulative explained variance of latent tokens.} Each curve uses the principal components of its own target; markers indicate $k_{95}/D$. The diagonal is the reference for an isotropic distribution.}
  \label{fig:s-spectra}
\end{figure}

\begin{figure}[t]
  \centering
  \includegraphics[width=\linewidth]{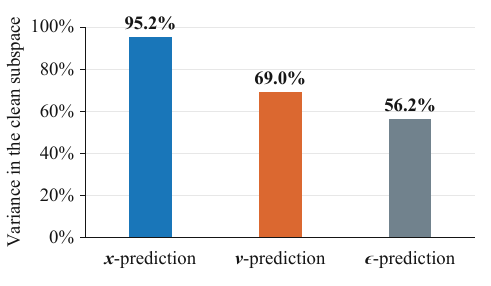}
  \caption{\textbf{Variance in the clean $k_{95}$ subspace of latent tokens.} The 36 leading principal directions of $\bx$ are fitted once and used for all three targets; each bar is the fraction $R_{\bm{q}}$ of the target's total variance that lies in this subspace (\cref{eq:s-share}).}
  \label{fig:s-subspace}
\end{figure}

\paragraph{Clean latents concentrate their variance in fewer directions.}
In each target's own PCA basis, the first eight components capture 83.5\% of the clean variance, 36.0\% of the velocity variance, and 13.9\% of the noise variance (\cref{fig:s-spectra}). The corresponding $k_{95}$ values are 36, 60, and 61, and the participation ratios are 3.7, 23.1, and 63.7 (\cref{tab:s-geometry}).

To compare the same directions across targets, let $U$ contain the 36 leading eigenvectors of $\Sigma_{\bx}$. The fraction of each target's variance in this subspace is
\begin{equation}
  R_{\bm{q}}=
  \frac{\operatorname{tr}(U^\top\Sigma_{\bm{q}}U)}
       {\operatorname{tr}(\Sigma_{\bm{q}})}.
  \label{eq:s-share}
\end{equation}
This subspace captures 95.2\% of the clean variance, 69.0\% of the velocity variance, and 56.2\% of the noise variance (\cref{fig:s-subspace}). Thus, the remaining 28 directions carry 31.0\% of the velocity variance but only 4.8\% of the clean variance.

In conclusion, XSR gives more faithful reconstructions than the velocity-only control under the same training schedule. These measurements suggest that predicting a target of lower effective dimension helps XSR preserve fidelity by concentrating its output on the directions in which HR content varies.

\section{Comparison with \texorpdfstring{$\bx$}{x}-Prediction SR Methods}
\label{sec:s-pix}

\begin{figure}[t]
  \centering
  \includegraphics[width=\linewidth]{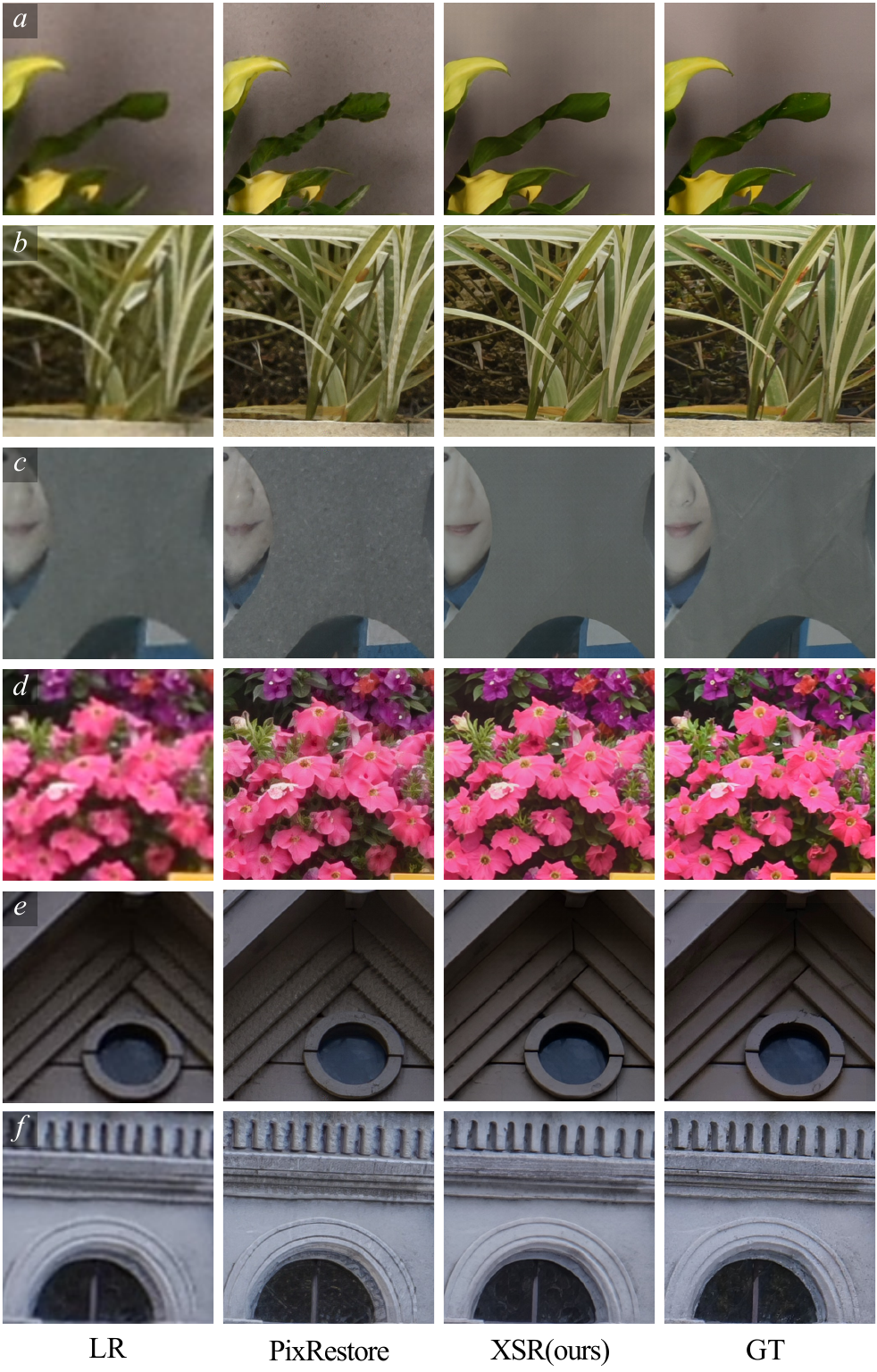}
  \caption{\textbf{Qualitative comparison with PixRestore~\cite{sun2026pixrestore} on real-world images.} PixRestore predicts clean pixels with a pixel-space DiT; XSR predicts clean latents with a pre-trained DiT. XSR avoids the speckle and grain of PixRestore on smooth surfaces (a, e) and the spurious marks on the cornice (f), while keeping leaf, petal, and molding structures closer to GT.}
  \label{fig:s-pix}
\end{figure}

\begin{table}[t]
  \centering
  \caption{\textbf{Comparison with the pixel-space $\bx$-prediction model PixRestore~\cite{sun2026pixrestore}.} PixRestore results are obtained by running its public release under our evaluation protocol. Better results are in \best{bold}.}
  \label{tab:s-pix}
  \setlength{\tabcolsep}{3pt}
  \begin{tabular}{@{}lcccc@{}}
    \toprule
    Method & PSNR $\uparrow$ & SSIM $\uparrow$ & LPIPS $\downarrow$ & DISTS $\downarrow$\\
    \midrule
    PixRestore~\cite{sun2026pixrestore} & 27.28 & 0.7783 & 0.2160 & 0.1708\\
    XSR (ours) & \best{28.73} & \best{0.8081} & \best{0.1746} & \best{0.1464}\\
    \bottomrule
  \end{tabular}
\end{table}

\paragraph{Background.}
JiT~\cite{li2026jit} trains its $\bx$-prediction models directly on pixels. One may therefore ask why XSR applies $\bx$-prediction to VAE latents instead. The recent PixRestore~\cite{sun2026pixrestore} offers a direct comparison. It is a unified image restoration model built on a pixel-space diffusion transformer without a VAE: the image is split into $8\times8$ pixel patches, and the network predicts the clean image and is trained with a velocity loss following JiT, while multi-layer DINOv2~\cite{oquab2024dinov2} features of the degraded input serve as conditions. PixRestore and XSR therefore share the prediction target but differ in where it is applied (pixels vs.\ latents) and in the prior they build on (restoration data alone vs.\ a pre-trained text-to-image model).

\paragraph{Results.}
We evaluate the publicly released PixRestore model on the DRealSR testset with the same protocol as for XSR. XSR is better on all metrics (\cref{tab:s-pix}). \Cref{fig:s-pix} shows where the differences arise. In \cref{fig:s-pix}~(a), PixRestore leaves dark specks on the smooth wall and gives the leaf a ragged, crumpled outline, whereas XSR produces a clean background and the single smooth twist of the leaf seen in GT. In \cref{fig:s-pix}~(b), PixRestore blotches the variegated leaves, while XSR keeps their pale margins and green centers distinct. In \cref{fig:s-pix}~(c), PixRestore introduces excessive fine grain, and XSR suppresses this grain. In \cref{fig:s-pix}~(d), XSR also separates the individual petunias and their yellow centers more clearly. In \cref{fig:s-pix}~(e), PixRestore gives the painted boards of the gable a sandy texture, while XSR keeps them flat with clean joints. In \cref{fig:s-pix}~(f), PixRestore engraves irregular marks along the cornice and inside the arch; XSR keeps the dentils regular.

\section{Ablation Studies of Three Training Stages}
\label{sec:s-stages}

\begin{figure*}[t]
  \centering
  \includegraphics[width=\textwidth,keepaspectratio]{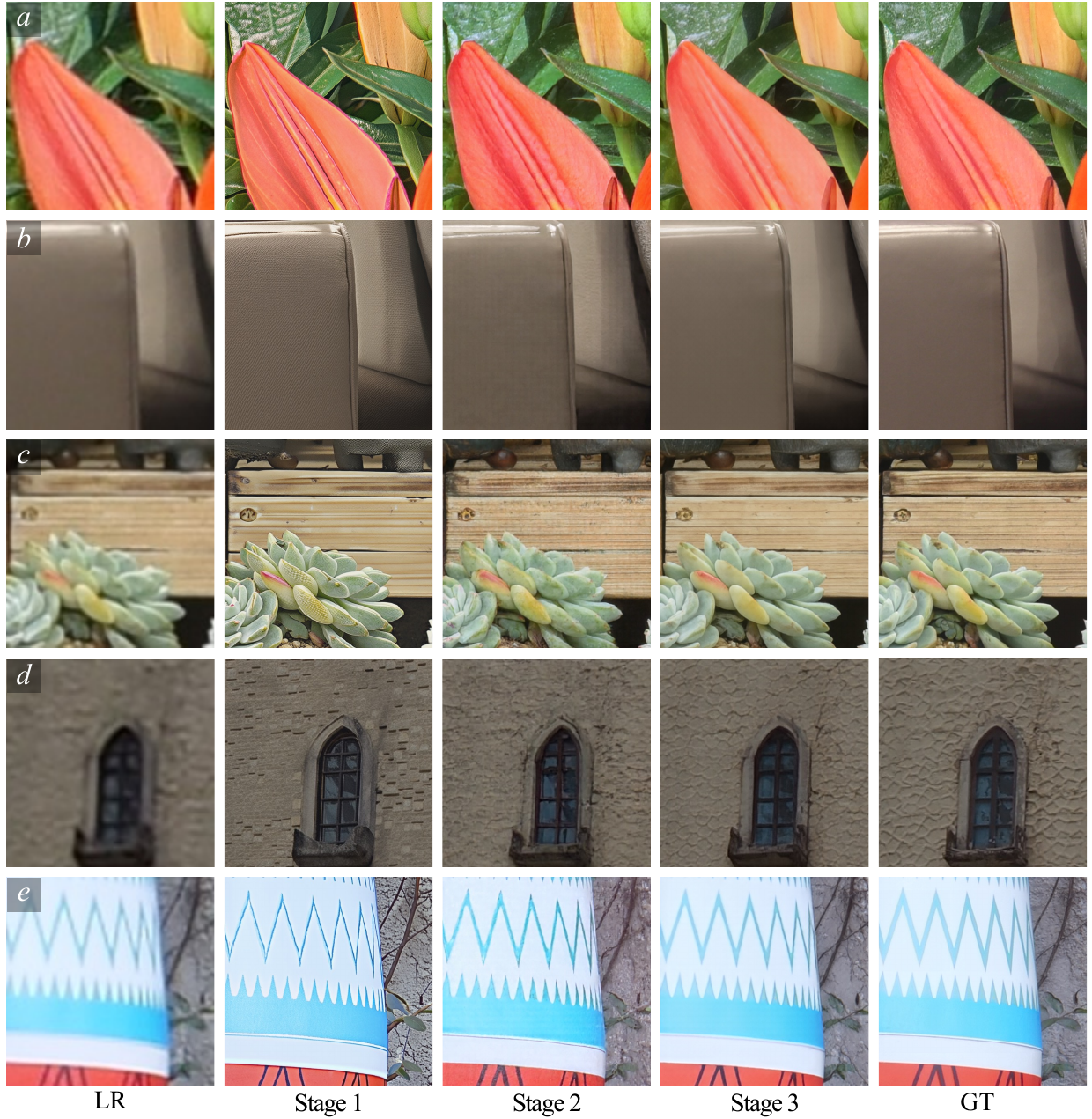}
  \caption{\textbf{Qualitative comparisons across the training stages.} Stage~1 synthesizes sharp but unfaithful texture. Stage~2 removes this texture and moves the outputs toward GT. Stage~3 keeps this fidelity with a single step and restores fine structure that Stage~2 smooths.}
  \label{fig:s-stages}
\end{figure*}

\begin{table}[t]
  \centering
  \caption{\textbf{Results after each training stage.} Stage~1 ($\bv$-prediction) and Stage~2 ($\bx$-prediction) are multi-step models, and Stage~3 is the one-step $\bx$-prediction model. The best result for each dataset is in \best{bold}.}
  \label{tab:s-stages}
  \setlength{\tabcolsep}{3.5pt}
  \begin{tabular}{@{}llcccc@{}}
    \toprule
    Dataset & Stage & PSNR $\uparrow$ & SSIM $\uparrow$ & LPIPS $\downarrow$ & DISTS $\downarrow$\\
    \midrule
    \multirow[c]{3}{*}{DRealSR} & Stage 1 & 23.82 & 0.6488 & 0.3663 & 0.2436\\
    & Stage 2 & 27.63 & 0.7750 & 0.2047 & 0.1558\\
    & Stage 3 & \best{28.73} & \best{0.8081} & \best{0.1746} & \best{0.1464}\\
    \midrule
    \multirow[c]{3}{*}{RealSR} & Stage 1 & 21.94 & 0.6380 & 0.3176 & 0.2227\\
    & Stage 2 & 24.69 & 0.7065 & 0.2116 & 0.1617\\
    & Stage 3 & \best{26.19} & \best{0.7556} & \best{0.1788} & \best{0.1516}\\
    \bottomrule
  \end{tabular}
\end{table}

\Cref{tab:s-stages} reports the four full-reference metrics of \cref{tab:quantitative} after each training stage on DRealSR and RealSR, and \cref{fig:s-stages} compares the corresponding outputs. The three stages play different roles: Stage~1 supplies a generative prior, Stage~2 converts it into fidelity, and Stage~3 keeps both in a single step.

\paragraph{Stage 1: a strong generative prior with low fidelity.}
Stage~1 adapts the SD3.5 text-to-image model for ISR by training only the LR stream, so it keeps the generative behavior of the backbone. As shown in \cref{fig:s-stages}, its details are sharp but often absent from the scene. It outlines the lily petal in magenta and adds yellow vein lines in \cref{fig:s-stages}~(a), weaves a fabric pattern into the smooth upholstery in \cref{fig:s-stages}~(b), stipples the succulent leaves with dots in \cref{fig:s-stages}~(c), and replaces the crazed plaster of the wall with a brick pattern in \cref{fig:s-stages}~(d). In \cref{fig:s-stages}~(e), it traces the cyan zigzag and the lower teeth with dark edges.

\paragraph{Stage 2: $\bx$-prediction trades invented texture for fidelity.}
As shown in \cref{tab:s-stages}, after progressive conversion to $\bx$-prediction, PSNR and SSIM increase, while LPIPS and DISTS decrease. The petal becomes smooth with fine veins as in GT, the upholstery becomes plain with its seam intact, the succulent leaves lose the dots and keep their reddish tips, and the bricks vanish from the wall. The output looks less crisp but is closer to GT.

\paragraph{Stage 3: one-step inference without loss of quality.}
Distillation reduces inference to a single step (0.273\,s per image, \cref{fig:timing}) and improves all metrics over Stage~2 on both datasets. Visually, Stage~3 keeps the contours and subdued surfaces of Stage~2 and restores some structure that Stage~2 had smoothed, such as the crazed relief of the wall and the dark crack beside the window in (d). This is consistent with the pixel-space reconstruction loss with an LPIPS term (\cref{eq:xsr-rec}), which rewards perceptual agreement with GT, acting together with distribution matching.

\section{Effectiveness of Progressive \texorpdfstring{$\bv$}{v}-to-\texorpdfstring{$\bx$}{x} Conversion}
\label{sec:s-conversion}

\paragraph{Design of the progressive $\bv$-to-$\bx$ conversion strategy in Stage~2.}
Stage~2 converts the Stage-1 velocity predictor to $\bx$-prediction in two phases (\cref{sec:stage2}). Phase~a trains only the x-Predict transformation block for 15k iterations on frozen features, and Phase~b trains it jointly with the LR stream and X-LoRA for 40k iterations. Across both phases, the loss weights of \cref{eq:xsr-schedule} move the supervision from the teacher term $\Lalign$ to the ground-truth term $\mathcal{L}_{\bv}$ (\cref{tab:s-schedule}). The alignment term dominates at the start and is removed only after the new head has learned to reproduce the clean latent implied by the teacher.

\begin{table}[t]
  \centering
  \caption{\textbf{Stage-2 supervision schedule} (\cref{eq:xsr-schedule}). Arrows denote linear changes within an interval; $\mathcal{L}_{\bx}$ keeps the weight 0.05 throughout.}
  \label{tab:s-schedule}
  \setlength{\tabcolsep}{3.5pt}
  \begin{tabular}{@{}cllcc@{}}
    \toprule
    Phase & Iterations & Trained modules & $\lambda_{\mathrm{align}}$ & $\lambda_{\bv}$\\
    \midrule
    a & 0--9k & x-Predict block & 1.0 & 0.1\\
    a & 9k--15k & x-Predict block & $1.0\to0.7$ & $0.1\to0.3$\\
    b & 15k--55k & all three$^{\dagger}$ & $0.7\to0$ & $0.3\to1.0$\\
    c & 55k--155k & all three$^{\dagger}$ & $0$ & $1.0$\\
    \bottomrule
    \multicolumn{5}{@{}l}{\scriptsize $^{\dagger}$x-Predict transformation block, LR stream, and X-LoRA.}
  \end{tabular}
\end{table}

\begin{figure}[t]
  \centering
  \includegraphics[width=\linewidth]{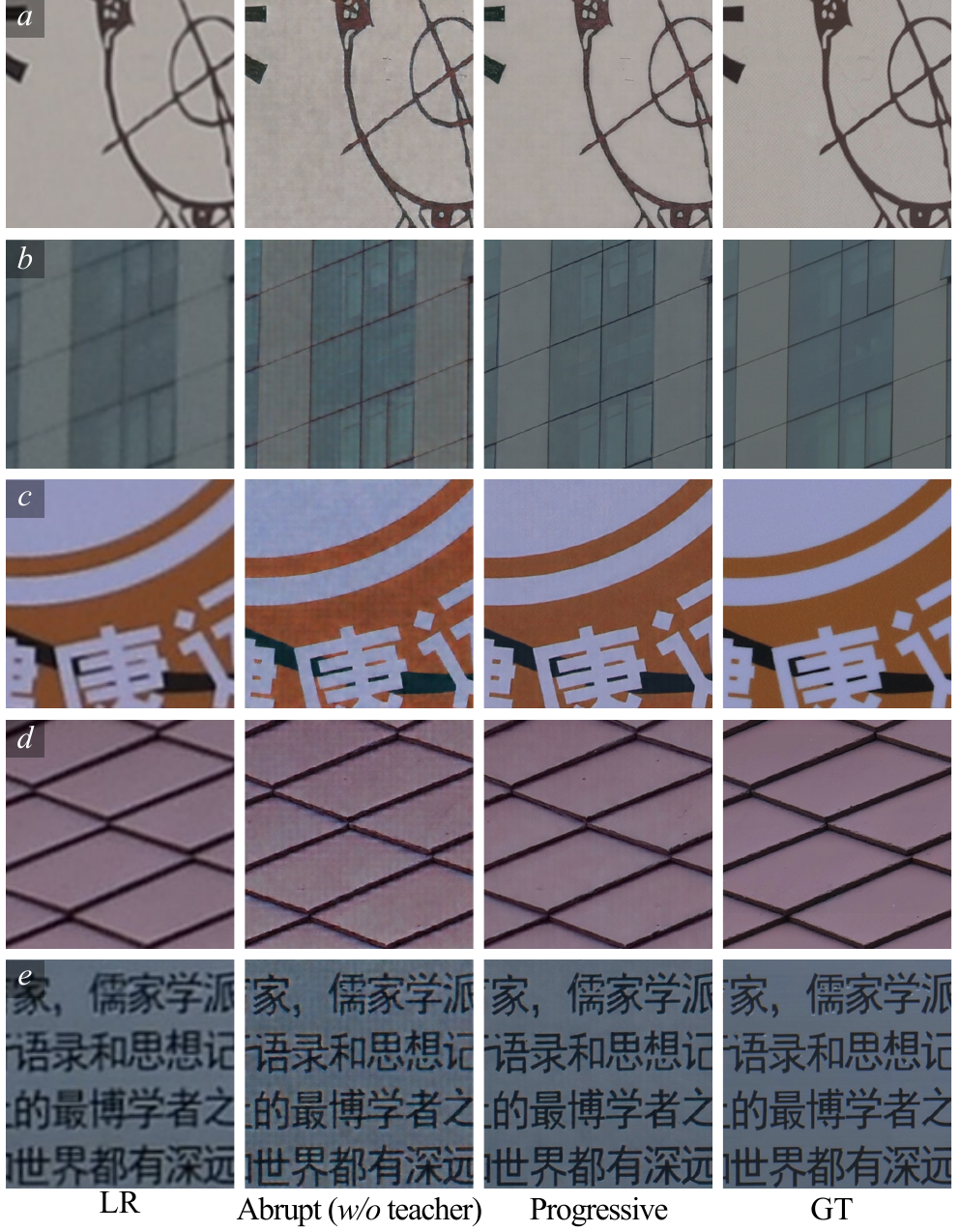}
  \caption{\textbf{Qualitative comparison between abrupt $\bv$-to-$\bx$ conversion and progressive $\bv$-to-$\bx$ conversion.} The abrupt variant supervises all modules with the ground truth from the start, \ie, without the Stage-1 teacher. It produces mottled or grid-like texture on flat regions and color fringes along edges (a--e); progressive conversion yields clean surfaces and edges close to GT.}
  \label{fig:s-conversion}
\end{figure}

\paragraph{Relationship between the progressive $\bv$-to-$\bx$ conversion strategy and the teacher model.}
The teacher is the frozen Stage-1 model, and $\Lalign$ pulls the new prediction $\bx_\theta$ toward the clean latent $\bx_\phi$ implied by its velocity (\cref{eq:xsr-teacher}). This target is computed from the same input as $\bx_\theta$, so it carries the generative prior and the LR guidance learned in Stage~1 in a form that the new head can match. The progressive schedule exists to exploit this target: it is defined as a gradual transfer of weight from $\Lalign$ to $\mathcal{L}_{\bv}$, and without a teacher there would be nothing to transfer from. The only remaining option would be to supervise all modules with the ground truth from the start, which is the abrupt conversion of \cref{tab:ablation}; we therefore label it ``w/o teacher'' in \cref{fig:s-conversion}. The comparison between the two variants thus evaluates the teacher and the schedule together, and its outcome supports both: the Stage-1 model is an effective teacher, and the progressive schedule is the means of using it.

\paragraph{Quantitative evidence.}
As reported in \cref{sec:ablation} and reproduced in \cref{tab:s-conversion}, progressive conversion lowers LPIPS by 0.0647 and DISTS by 0.0622 for the same 55k iterations on the DRealSR test set. The advantage persists when the abrupt variant is trained for 5k more iterations: LPIPS remains lower by 0.0544.

\begin{table}[t]
  \centering
  \caption{\textbf{Quantitative comparison between abrupt $\bv$-to-$\bx$ conversion and progressive $\bv$-to-$\bx$ conversion on the DRealSR test set} (reproduced from \cref{tab:ablation}). Iterations are counted in Stage~2. The best results are in \best{bold}.}
  \label{tab:s-conversion}
  \setlength{\tabcolsep}{6pt}
  \begin{tabular}{@{}lccc@{}}
    \toprule
    Variant & PSNR $\uparrow$ & LPIPS $\downarrow$ & DISTS $\downarrow$\\
    \midrule
    Abrupt, 55k & 26.66 & 0.2776 & 0.2201\\
    Abrupt, 60k & 26.50 & 0.2673 & 0.2166\\
    Progressive, 55k & \best{27.00} & \best{0.2129} & \best{0.1579}\\
    \bottomrule
  \end{tabular}
\end{table}

\paragraph{Qualitative evidence.}
As shown in \cref{fig:s-conversion}, the abrupt variant produces two recurring artifacts that progressive conversion avoids: a fine mottled or grid-like texture on flat regions, and color fringes along edges. On the printed drawing as shown in \cref{fig:s-conversion}~(a), it mottles the paper and splits each stroke into a reddish core with dark blue-green borders. On the facade as shown in \cref{fig:s-conversion}~(b), it draws vertical striations over the pale panels. On the sign as shown in \cref{fig:s-conversion}~(c), it shifts the orange toward red-brown with a blotchy surface. On the roof as shown in \cref{fig:s-conversion}~(d), it adds grain and fine streaks to the tiles, and on the page of text as shown in \cref{fig:s-conversion}~(e), it overlays a grid on the background and adds brown fringes to the characters. The progressive conversion strategy yields clean paper, plain panels, flat colors, smooth tiles, and crisp characters on a uniform background, all close to GT. These artifacts are structured but low in amplitude, so they affect LPIPS and DISTS much more than PSNR, in line with \cref{tab:s-conversion}. We attribute them to the abrupt variant having to change its output space and its features at the same time, which yields latents that the VAE decoder renders as periodic patterns and color shifts; the progressive schedule avoids this by adapting the head before the features (\cref{sec:stage2}).

\section{Notation and Derivations}
\label{sec:s-notation}

\begin{table*}[t]
  \centering
  \caption{\textbf{Notation of the main paper.} Equation and section numbers refer to the main paper.}
  \label{tab:s-notation}
  \setlength{\tabcolsep}{6pt}
  \renewcommand{\arraystretch}{1.2}
  \begin{tabular}{@{}>{\raggedright\arraybackslash}p{0.17\textwidth}>{\raggedright\arraybackslash}p{0.66\textwidth}>{\raggedright\arraybackslash}p{0.12\textwidth}@{}}
    \toprule
    Symbol & Meaning & Defined in\\
    \midrule
    \multicolumn{3}{@{}l}{\emph{Images, latents, and conditions}}\\
    $\ILR$, $\IHR$, $\ISR$ & LR input bicubically upsampled to the target size, HR ground truth, and restored image & \cref{sec:method-overview}, \cref{eq:xsr-student}\\
    $\mathcal{E}$, $\mathcal{D}$ & Frozen encoder and decoder of the SD3.5 VAE & \cref{sec:method-overview}\\
    $\bx$, $\by$ & Clean HR latent $\mathcal{E}(\IHR)$ and LR latent $\mathcal{E}(\ILR)$ & \cref{sec:method-overview}\\
    $\bc$ & Text embedding of the prompt & Secs.~\labelcref{sec:method-overview}, \labelcref{sec:setup}\\
    \midrule
    \multicolumn{3}{@{}l}{\emph{Flow path}}\\
    $t$ & Time from noise ($t=0$) to data ($t=1$); $\operatorname{logit}(t)\sim\mathcal{N}(-0.8,0.8^2)$ during training & \cref{eq:xsr-flow}\\
    $\beps$ & Standard Gaussian noise & \cref{eq:xsr-flow}\\
    $\bz_t$ & Noisy latent $\bz_t=t\bx+(1-t)\beps$ & \cref{eq:xsr-flow}\\
    $\bv$ & Flow velocity $\bv=\bx-\beps$ & \cref{eq:xsr-flow}\\
    \midrule
    \multicolumn{3}{@{}l}{\emph{Networks and predictions}}\\
    $\bm{h}$, $\bm{e}$ & Noise-stream tokens after the last DiT block; timestep plus pooled-text embedding used by AdaLN & \cref{eq:xsr-xhead}\\
    LR stream & Extra token stream fed with patchified $\by$; joins the joint attention through zero-initialized injection layers and has its own output projection and depth-wise convolution & \cref{sec:stage1}\\
    Velocity-Field Predict block & Final layer of the pre-trained SD3.5 transformer, mapping $\bm{h}$ to a velocity; frozen in all stages & Secs.~\labelcref{sec:stage1}, \labelcref{sec:stage2}\\
    $\phi$; $\bv_\phi$, $\bx_\phi$ & Parameters trained in Stage~1 (LR stream); the Stage-1 velocity and the clean latent it implies, which serves as the teacher target in Stage~2 & Eqs.~\labelcref{eq:xsr-stage1}, \labelcref{eq:xsr-teacher}\\
    $\theta$; $\bx_\theta$, $\bv_\theta$ & Parameters trained in Stages~2 and~3 (x-Predict transformation block, X-LoRA, LR stream); the clean-latent prediction and the velocity it induces & Eqs.~\labelcref{eq:xsr-xhead}, \labelcref{eq:xsr-induced-v}\\
    $\mathcal{H}_{\bx}$ & x-Predict transformation block, $\operatorname{Unpatchify}\circ\operatorname{Linear}\circ\operatorname{AdaLN}$ & \cref{eq:xsr-xhead}\\
    $\bm{W}$; $\bm{B}$, $\bm{A}$ & Frozen attention projection of the noise stream; rank-32 X-LoRA factors, giving $\bm{W}+\bm{B}\bm{A}$ & \cref{sec:stage2}\\
    $\hx$, $\tau$ & Output of the one-step student and its time label & \cref{eq:xsr-student}\\
    $\hz_t$; $\xreal$, $\xfake$ & Re-noised student output $t\hx+(1-t)\beps$; clean-latent predictions of the real and fake score models & \cref{sec:stage3}\\
    \midrule
    \multicolumn{3}{@{}l}{\emph{Objectives and weights}}\\
    $\mathcal{L}_{\mathrm{S1}}$ & Stage-1 velocity loss & \cref{eq:xsr-stage1}\\
    $\mathcal{L}_{\bv}$, $\mathcal{L}_{\bx}$, $\Lalign$ & Ground-truth velocity loss, ground-truth clean-latent loss, and alignment to the teacher in Stage~2 & \cref{eq:xsr-stage2-terms}\\
    $\lambda_{\bv}$, $\lambda_{\mathrm{align}}$ & Weights of $\mathcal{L}_{\bv}$ and $\Lalign$ & \cref{eq:xsr-stage2}\\
    $s$, $u$ & Ramp variables of Phases~a and~b in Stage~2 & \cref{eq:xsr-schedule}\\
    $\mathcal{L}_{\mathrm{S2}}$ & Stage-2 objective $\mathcal{L}_{\mathrm{S2}}=\lambda_{\mathrm{align}}\Lalign+\lambda_{\bv}\mathcal{L}_{\bv}+0.05\,\mathcal{L}_{\bx}$ & Eqs.~\labelcref{eq:xsr-stage2}, \labelcref{eq:xsr-schedule}\\
    $\mathcal{L}_{\mathrm{rec}}$, $\mathcal{L}_{\mathrm{DMD}}$ & Pixel-space reconstruction loss, distribution matching loss & \cref{eq:xsr-rec}\\
    $\lambda_{\mathrm{DMD}}$, $\lambda_0$, $k$ & Weight of $\mathcal{L}_{\mathrm{DMD}}$, its base value, and the Stage-3 iteration index & \cref{sec:stage3}\\
    $\mathcal{L}_{\mathrm{S3}}$ & Stage-3 total student objective $\mathcal{L}_{\mathrm{S3}}=\mathcal{L}_{\mathrm{rec}}+\lambda_{\mathrm{DMD}}\,\mathcal{L}_{\mathrm{DMD}}$ & \cref{eq:xsr-rec}\\
    \bottomrule
  \end{tabular}
\end{table*}

\Cref{tab:s-notation} lists the symbols used in \cref{sec:method,sec:experiments} of the main paper. The paragraphs below derive the relations used there and expand on details that the main paper states only briefly.

\paragraph{Time convention and the SD3.5 backbone.}
SD3.5~\cite{esser2024sd3} uses a noise level $\sigma\in[0,1]$ with $\bm{x}_\sigma=(1-\sigma)\bx+\sigma\beps$ and is trained to predict $\beps-\bx$. With $\sigma=1-t$, we have $\bm{x}_\sigma=\bz_t$ and $\beps-\bx=-\bv$, so feeding the backbone $1-t$ and negating its output (\cref{sec:stage1}) yields the velocity $\bv$ of \cref{eq:xsr-flow}. Training times are drawn as $t=\operatorname{sigmoid}(\xi)$ with $\xi\sim\mathcal{N}(-0.8,0.8^2)$.

\paragraph{x-Predict transformation block.}
SD3.5 patchifies the 16-channel latent with patch size 2, so each noise-stream token corresponds to a $2\times2\times16$ latent patch, the 64-dimensional unit analyzed in \cref{sec:s-geometry-argument}. The x-Predict transformation block has the structure of the final layer of SD3.5. AdaLN normalizes each token of $\bm{h}$ and modulates it with a scale and a shift regressed from $\bm{e}$, the linear layer maps the result to the 64 values of a latent patch, and unpatchifying arranges the patches into a latent of the input size.

\paragraph{X-LoRA and the x-DiT block.}
For a frozen projection $\bm{W}\in\mathbb{R}^{d_{\mathrm{out}}\times d_{\mathrm{in}}}$ of the noise stream, X-LoRA computes $(\bm{W}+\bm{B}\bm{A})\bm{h}$ with $\bm{B}\in\mathbb{R}^{d_{\mathrm{out}}\times32}$ and $\bm{A}\in\mathbb{R}^{32\times d_{\mathrm{in}}}$, and only $\bm{A}$ and $\bm{B}$ are trained. A DiT block whose noise-stream attention projections carry X-LoRA is called an x-DiT block (\cref{fig:overview}). X-LoRA is disabled in Phase~a and is trained from Phase~b onward, including in Stage~3.

\paragraph{Distribution matching.}
Both score models predict clean latents from the re-noised output $\hz_t=t\hx+(1-t)\beps$ with $t\sim\mathcal{U}(0.1,0.9)$. For the real score model, classifier-free guidance~\cite{ho2022cfg} combines the conditional and unconditional predictions as $\xreal=\bx_{\mathrm{real}}^{\varnothing}+7\,(\bx_{\mathrm{real}}^{\bc}-\bx_{\mathrm{real}}^{\varnothing})$. Following DMD~\cite{yin2024dmd,yin2024dmd2}, the gradient of $\mathcal{L}_{\mathrm{DMD}}$ with respect to $\hx$ is proportional to $\xfake-\xreal$, up to a positive per-sample weight, so a gradient step moves the student output toward what the real model predicts and away from what the fake model predicts. The fake score model is trained with the denoising loss on $\hz_t$, using the detached student output as its clean target, so that it follows the current output distribution of the student. The student minimizes $\mathcal{L}_{\mathrm{S3}}=\mathcal{L}_{\mathrm{rec}}+\lambda_{\mathrm{DMD}}\mathcal{L}_{\mathrm{DMD}}$, where $\|\cdot\|^2$ in \cref{eq:xsr-rec} is the per-pixel mean squared error on decoded images and LPIPS uses the AlexNet backbone (\cref{sec:setup}). At inference, only \cref{eq:xsr-student} and the VAE decoder are evaluated.

\end{document}